%% file: iclr2027_conference.tex
\documentclass{article} 
\usepackage{iclr2027_conference,times}

\input{math_commands.tex}

\usepackage[utf8]{inputenc} 
\usepackage{booktabs,multirow,amsmath,amssymb,pifont,csquotes}

\usepackage{hyperref}
\usepackage{url}
\usepackage{booktabs}
\usepackage{pifont}

\definecolor{textpurple}{RGB}{135,89,201}
\newcommand{\revised}[1]{\textcolor{black}{#1}}

\usepackage{subcaption}
\usepackage{cleveref}

\usepackage[T1]{fontenc}    
\usepackage{amsfonts}       
\usepackage{nicefrac}       
\usepackage{microtype}      
\usepackage{xcolor}         
\usepackage{amsmath}
\usepackage{graphicx}

\usepackage{amsthm}
\newtheorem{lemma}{Lemma} 

\usepackage{enumitem}
\usepackage{float}
\usepackage{algorithm}
\usepackage{algpseudocode}
\usepackage{amsthm}
\usepackage{caption}
\usepackage{listings}
\lstdefinestyle{promptstyle}{
    basicstyle=\ttfamily\small,
    breaklines=true,
    columns=fullflexible,
    frame=single,
    backgroundcolor=\color{gray!5},
    rulecolor=\color{gray!30},
    xleftmargin=0.5em,
    xrightmargin=0.5em,
    aboveskip=1em,
    belowskip=1em
}

\usepackage[table]{xcolor}
\usepackage{wrapfig}

\crefname{section}{Sec.}{Secs.}
\Crefname{section}{Section}{Sections}
\crefname{table}{Tab.}{Tabs.}
\Crefname{table}{Table}{Tables}
\crefname{figure}{Fig.}{Figs.}
\Crefname{figure}{Figure}{Figures}
\crefname{equation}{Eq.}{Eqs.}
\Crefname{equation}{Equation}{Equations}
\crefname{algorithm}{Algorithm}{Algorithms}
\crefname{lstlisting}{listing}{listings}   
\Crefname{lstlisting}{Listing}{Listings}

\newtheorem{proposition}{Proposition}

\definecolor{mygreen}{RGB}{58,181,76}
\definecolor{Light}{HTML}{e7f5fe}

\title{DESA: Delivered-Energy Spectral Allocation for Merging Reinforced Experts}

\iclrfinalcopy

\author{%
\textbf{Hongbo Zhao}~$^{1,2}$\thanks{These authors contributed equally to this work.} \quad
\textbf{Fanhu Zeng}~$^{3*}$ \quad
\textbf{Mingkun Yang}~$^{4*}$  \quad
\textbf{Fei Zhu}~$^{5}$  \\
\textbf{Zhibo Yang}~$^{4}$\thanks{Corresponding authors.} \quad
\textbf{Shuai Bai}~$^{4}$ \quad
\textbf{Gaofeng Meng}~$^{1,2,5}$ \quad
\textbf{Zhaoxiang Zhang}~$^{1,2\dag}$
\\
{\normalfont $^{1}$Institute of Automation, Chinese Academy of Sciences} \\
{\normalfont $^{2}$University of Chinese Academy of Sciences} \quad
{\normalfont $^{3}$Imperial College London} \\
{\normalfont $^{4}$Alibaba Token Hub, Alibaba Group} \quad
{\normalfont $^{5}$CAIR, HKISI-CAS}
}

\begin{document}

\maketitle

\input{sec/0_abstract}

\input{sec/1_intro}
\input{sec/2_related_work}
\input{sec/3_analysis}
\input{sec/4_method}

\input{sec/5_experiment}

\input{sec/6_conclusion}


\subsection*{AI use statement}

Generative AI tools were used to improve the grammar and readability of the
manuscript. We have reviewed all AI-assisted work. 
The tool was not used to generate research ideas, methodologies, or experimental results. 
All AI-assisted edits were reviewed and approved by the authors to ensure that they
preserved the intended technical meaning. The authors take full responsibility for the final content
of this work, including all text edited with the assistance of generative AI.

\bibliography{iclr2027_conference}
\bibliographystyle{iclr2027_conference}

\clearpage
\input{sec/x_appendix_A}

\input{sec/x_appendix_B}

\end{document}

%% file: math_commands.tex
\usepackage{amsmath,amsfonts,bm}

\def\eqref#1{equation~\ref{#1}}

\def\1{\bm{1}}

\def\ve{{\bm{e}}}

\def\mW{{\bm{W}}}

\DeclareMathAlphabet{\mathsfit}{\encodingdefault}{\sfdefault}{m}{sl}
\SetMathAlphabet{\mathsfit}{bold}{\encodingdefault}{\sfdefault}{bx}{n}

\def\gB{{\mathcal{B}}}



%% file: sec/0_abstract.tex
\begin{abstract}
Model merging provides a practical way to combine multiple experts into a single model without retraining or increasing inference cost. However, existing merging methods are largely developed for supervised fine-tuning and do not account for the distinctive structure of reinforcement learning with verifiable rewards (RLVR) updates. 
We show that RLVR task vectors exhibit two properties that are especially important for merging: \textit{(i)} apparent sparsity under low-precision representation, and \textit{(ii)} substantial heterogeneity in update energy across experts. These properties make sparsification-based heuristics unreliable and cause existing spectral methods to impose an uneven, supply-determined allocation of delivered energy, which strongly affects axis-wise recovery after merging. 
Motivated by this observation, we propose DESA (\textbf{D}elivered-\textbf{E}nergy \textbf{S}pectral \textbf{A}llocation), a spectral merging method that explicitly reallocates expert-level delivered energy while preserving a shared spectral frame. DESA introduces controlled budget equalization across experts together with retention floors that prevent under-allocation to experts whose capabilities are sensitive to reduced budget. 
Across both language and vision-language RLVR expert pools, DESA consistently outperforms strong baselines in average accuracy and recovery. Our results identify explicit delivered-energy allocation as a key ingredient for merging RL-trained experts. Code has been released at \url{https://github.com/bjzhb666/DESA}.
\end{abstract}

%% file: sec/1_intro.tex
\section{Introduction}
\label{sec:intro}
Reinforcement learning with verifiable rewards (RLVR) has rapidly become a standard post-training stage for foundation models, driving gains in domains such as mathematics~\citep{shao2024deepseekmath}, tool use~\citep{qian2025toolrl}, embodied decision making~\citep{feng2025group}, and other tasks where correctness can be checked automatically. A common practical workflow is to run RLVR separately on different domains to avoid multi-reward conflicts~\citep{bai2025qwen3,yang2025qwen3}, producing a collection of domain-specialized experts.
This creates a natural consolidation problem: how can we combine these reinforced experts into a single model that preserves their complementary strengths?
Model merging~\citep{yang2024model} is an appealing answer because it requires neither original training data nor additional retraining, and it adds no inference-time overhead.

However, most existing model merging methods were designed for supervised finetuning~\citep{DARE,yadav2023ties,zeng2025robustmerge}, not the update structure induced by RLVR.
Sparsification-based methods~\citep{DARE,yadav2023ties} assume that useful merge signals live in individual parameters, for example, in large-magnitude entries, sign agreement, or sparsity patterns, while spectral methods~\citep{gargiulo2025task,marczak2025no} shift to low-rank structure and implicitly determine how merge budget is distributed across experts. 
However, for RLVR-trained experts, it is unclear whether the coordinate-level signals used by sparsification methods or the default budget split induced by spectral methods are appropriate. 
We therefore begin by characterizing RLVR task vectors themselves and asking what these properties imply for merging.

This characterization reveals two properties of RLVR task vectors that are especially consequential for merging: \textit{apparent sparsity} under low-precision representation~\citep{zhu2025path} and \textit{substantial heterogeneity} in the overall magnitude of expert updates (see~\Cref {fig:sec32}). 
Because RLVR moves weights by only a tiny fraction of the base-model norm, a large fraction of the entries in each task vector quantize to zero under bf16, making magnitude rankings unstable and sign agreement largely uninformative across experts.
At the same time, experts can differ substantially in the overall magnitude of their updates, leading to large differences in total update energy across experts. In spectral merging, the energy retained from each expert therefore determines not only which directions are preserved, but also how much of that expert’s update enters the merged model.
Existing spectral operators therefore induce an uneven, supply-determined allocation of delivered energy, and we show that this allocation strongly affects axis-wise recovery after merging. 
This reframes RLVR expert merging as an allocation problem: once updates are represented in spectral form, the key question is not only which directions to keep, but how much delivered energy each expert should receive.

Motivated by this view, we propose DESA (\textbf{D}elivered-\textbf{E}nergy \textbf{S}pectral \textbf{A}llocation), a training-free spectral merging method that preserves a shared spectral frame while explicitly reallocating expert-level delivered energy. Unlike prior spectral methods, which inherit a supply-determined budget split from retained spectral mass, DESA formulates merging as a constrained allocation problem over expert-level spectral energy, combining controlled budget equalization with retention floors to avoid overdrawing vulnerable experts. It solves for target expert budgets under a fixed total budget and minimum-retention constraints, then implements them by rescaling the retained singular values in the shared spectral frame.
Across both language and vision-language RLVR expert pools, DESA consistently outperforms strong baselines, improving mean recovery by 7.96\% on language and 22.57\% on vision-language, and in some cases even exceeds joint RL training. 
Together, these results point to explicit delivered-energy allocation as a key ingredient in merging RL-trained experts.
Our contributions are threefold:

\begin{figure}[t]
  \centering
  \begin{subfigure}[t]{0.33\textwidth}
    \includegraphics[width=\linewidth]{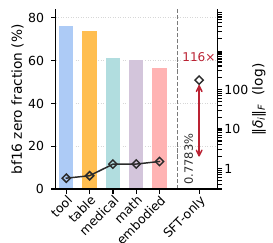}
    \phantomsubcaption  
    \label{fig:sparsity}
  \end{subfigure}\hfill
  \begin{subfigure}[t]{0.33\textwidth}
    \includegraphics[width=\linewidth]{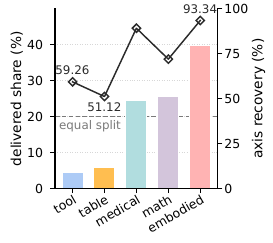}
    \phantomsubcaption
    \label{fig:budget-recovery}
  \end{subfigure}\hfill
  \begin{subfigure}[t]{0.33\textwidth}
    \includegraphics[width=\linewidth]{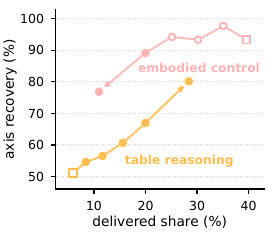}
    \phantomsubcaption
    \label{fig:dose}
  \end{subfigure}
  \vspace{-18pt}
  \caption{\textbf{RLVR task vectors exhibit apparent sparsity and energy heterogeneity.}
(a) RLVR task vectors have high bf16 zero fractions because their displacements are extremely small; an SFT-only control moves much farther.
(b) Delivered-energy shares are highly uneven and broadly track recovery on each expert axis.
(c) Varying delivered share changes axis recovery accordingly, motivating explicit budget allocation;
squares mark the TSV operator of (b), filled circles mark where more share bought a clear gain, and
hollow circles mark where it bought little.}
  \label{fig:sec32}
\vspace{-15pt}
\end{figure}

\begin{itemize}
    \item We characterize RLVR task vectors and identify two properties in this regime: apparent sparsity and substantial heterogeneity in the overall magnitude of expert updates.
    \item We propose DESA, a spectral merging method that explicitly reallocates expert-level delivered energy while preserving a shared spectral frame. It introduces controlled budget equalization together with retention floors to protect vulnerable expert capabilities.
    \item Across both language and vision-language RLVR expert pools, DESA consistently improves average accuracy and recovery over strong baselines. Our results identify explicit delivered-energy allocation as a key ingredient for merging RL-trained experts.
\end{itemize}

%% file: sec/2_related_work.tex
\section{Related Work}
\label{sec:related}

\textbf{Model Merging.}
Model merging studies how to combine multiple expert checkpoints into a single model that aims to retain their complementary capabilities~\citep{ilharco2022editing,yang2024model,wortsman2022model}.
We consider the standard setting, where all experts are derived from the same initialization and are merged through their task vectors. 
Existing methods can be broadly organized into three families.
\textit{(i)} \emph{Linear interpolation} adds scaled task vectors back to the base under a single
global coefficient~\citep{ilharco2022editing,wortsman2022model}.
\textit{(ii)} \emph{Sparsification-based} methods operate coordinate by coordinate, trimming redundant
or sign-conflicting entries of each task vector before
combination~\citep{yadav2023ties,DARE,he2024localize,yuan2026behavior,zeng2025robustmerge,wu2026sparsity}.
\textit{(iii)} \emph{Spectral and subspace} methods merge in the SVD bases of the task vectors, with the retained singular structure implicitly determining how merge budget is distributed across directions~\citep{stoica2025model,gargiulo2025task,marczak2025no,zhu2026iso,li2026shared, zhang2026dc}.
\revised{Recent works also explore singular-value calibration and norm conditioning, either by post-processing the spectrum of an already-merged update via training-free calibration~\citep{li2026shared}, or test-time adaptation~\citep{li2026swim}, or by pre-conditioning task-vector norms via distillation~\citep{yoshida2026distac}. In contrast, DESA is a standalone, training-free operator that preserves expert attribution in the shared spectral frame and explicitly reallocates expert-block-delivered energy.
}

\textbf{Post-training with RLVR.}
Reinforcement learning has become the standard stage of LLM post-training~\citep{yang2025qwen3,guo2025deepseek}. 
Early pipelines optimize a reward learned from human preferences to align instruction-following
behavior~\citep{ouyang2022training,rafailov2023direct}; recent ones replace that reward with
programmatic verifiers and use RL with verifiable rewards to sharpen reasoning, mathematics,
and code~\citep{shao2024deepseekmath,guo2025deepseek,lambert2024tulu,zheng2025gspo,yu2025dapo,wu2025reinforcing,zhaommcompass}. Since each run
specializes one shared base model on one verifiable domain, practitioners accumulate exactly
the ingredients a merging method consumes.

How RL moves weights, however, differs from supervised finetuning. RL updates appear
extremely sparse, concentrating in a small subnetwork and leaving most parameters
untouched~\citep{mukherjee2025reinforcement,yuan2026behavior}. \citet{zhu2025path} attribute this
sparsity to a geometric bias rather than to genuine locality: KL-anchored RL steps are
steered off the principal directions of the pretrained weights into low-curvature,
spectrum-preserving subspaces, whereas SFT targets principal weights and distorts the
spectrum. 
RL updates are also low-dimensional in time; the top singular subspace of the
update accounts for nearly all of the reasoning gain and evolves close to linearly during
training~\citep{yuchen2026predictability}. 
Together, these findings indicate that RL
post-training leaves a distinctive spectral signature in the weights, which motivates
designing a merging algorithm specifically for RLVR post-trained experts.

%% file: sec/3_analysis.tex
\section{Merging RLVR Experts as Budget Allocation}
\label{sec:analysis}

\subsection{Preliminaries and Notation} \label{sec:31notation}
\textbf{Task vectors.}
Expert $i$'s {task vector} is its displacement from the shared initialization, $\bm  \delta_i =\bm \theta_i - \bm\theta_0$~\citep{ilharco2022editing}, where all $N$ experts descend from the same base model $\bm \theta_0$. 
A merging operator maps $\{\bm \delta_i\}$ to
one  merged displacement $\bm{\Delta}_m$, giving the merged model $\bm \theta_0 + \bm{\Delta}_m$.

\textbf{Merging signals and delivered budget.}
Existing merging methods differ mainly in whether they rely on coordinate-level signals, such as magnitude or sign agreement, or instead merge low-rank spectral structure. 
To quantify how much of each expert enters the merged model across such operators, let
$
E_i = \|\bm \delta_i\|_F^2
$
denote the supplied energy of expert $i$'s task vector, and write the merged update as a sum of expert-attributed terms, $\bm \Delta_m = \sum_i \bm c_i,$ where $\bm c_i$ denotes the expert-attributed contribution of expert $i$ to the merged update. 
We then use the Frobenius energy $\|\bm c_i\|_F^2$ as an operational measure of delivered energy. The corresponding delivered-budget share for expert $i$ is $\mathrm{share}_i = \frac{\|\bm c_i\|_F^2}{\sum_j \|\bm c_j\|_F^2}.$
For spectral merging, this share coincides with the retained spectral-energy share of each expert in the pooled decomposition.

\textbf{Recovery.}
Every domain is scored against the expert trained for it. We report \emph{recovery}~\citep{he2025mergebench}, $(\text{merged}-\text{base})/(\text{expert}-\text{base})$, the fraction of that expert's own RLVR gain on its domain that survives merging: $100\%$ matches the expert and $0\%$ matches the base model.
Values above 100\% are possible when merging exceeds the corresponding expert.

\subsection{RLVR Task Vectors: Signals and Energy}
\label{sec:3.2}
In this section, we characterize RLVR task vectors through two properties: apparent sparsity and energy heterogeneity, and study what these properties imply for existing merging operators. 
We show that coordinate-based rules become unreliable in this regime, while spectral operators implicitly allocate an uneven delivered-energy budget across experts, which in turn affects domain-wise recovery.

\textbf{Apparent Sparsity.}
Recent work reports that RLVR task vectors are
sparse~\citep{zhu2025path,yuan2026behavior,mukherjee2025reinforcement}, and \citet{zhu2025path}
attribute that sparsity to bf16 quantization. 
We observe the same phenomenon and refer to it as \emph{apparent sparsity}, since it is driven by representation precision relative to the small magnitude of RLVR displacements.
Across experts, $72.48\%$ of task-vector coordinates quantize to zero in bf16 on average. 
The RLVR displacements are extremely small, averaging 0.1268\% of the base model’s Frobenius norm across experts, which leaves many coordinates below bf16 resolution. Consistent with this interpretation, experts with larger displacements tend to exhibit lower zero fractions
(\Cref{fig:sparsity}). 
By contrast, an SFT-only checkpoint trained from the same
$\bm \theta_0$ has displacement $27.86\%$ of the base model’s Frobenius norm, over two orders of magnitude larger, and shows almost no such quantization loss.

This apparent sparsity makes coordinate-level merging signals unreliable. 
Magnitude-based selection assumes a meaningful ordering of coordinates, but only 27.52\% remain non-zero in bf16, leaving most entries tied at zero. 
Sign-based arbitration is similarly weak: pairwise sign agreement is only 0.5077 across expert pairs, i.e., essentially random, and task vectors are nearly orthogonal (cosine similarity 0.0018). Thus, low-precision representation undermines magnitude cues, while the geometry of the task vectors undermines sign cues.
More importantly, neither provides an explicit notion of how much merge budget each expert should receive. This motivates moving to spectral representations, where merge budget is expressed through energy aggregated over singular directions rather than quantized coordinates.

\textbf{Heterogeneity and Delivered Energy.}
\label{sec:delivered}
RLVR updates are small in absolute scale, but their magnitudes vary substantially across experts: the task vectors in our pool differ in Frobenius norm by a factor of
$2.65$, hence in energy $E_i$ by $7.02$. This heterogeneity matters especially for spectral merging.
Spectral operators are usually motivated as preserving, for each expert, the directions that carry most of its update~\citep{gargiulo2025task,marczak2025no,
zhu2026iso}.
More importantly, in spectral merging, the retained spectral energy of each expert also determines how much of its update enters the merged model. In this sense, retaining energy is also allocating budget.

\revised{For standard spectral merging ($\Delta_{\mathrm{TSV}}$), this statement holds as an exact mathematical identity (\Cref{prop1}, Appendix~\ref{sec:app-proposition}).
Let $c_i = \tilde{U}_{:,B_i}\mathrm{diag}(s_{B_i})\tilde{V}_{B_i,:}$ denote expert $i$'s attributed contribution reconstructed in the shared orthogonal frame ($\tilde{U}^\top\tilde{U}=I, \tilde{V}\tilde{V}^\top=I$), where $B_i$ indexes its top-$k$ retained singular directions. Because orthonormal multiplication preserves the Frobenius norm, the delivered energy equals the retained spectral energy: $\|c_i\|_F^2 = \sum_{a\in B_i} s_a^2 = e_i = E_i\,\mathrm{ef}_k(i)$, where $\mathrm{ef}_k(i)$ is the fraction of expert $i$'s total energy $E_i$ carried by its top-$k$ directions. Consequently, the delivered-budget share is identical to the retained spectral-energy share $\alpha_i$:}
\revised{$
\mathrm{share}_i^{\mathrm{TSV}} = \frac{\|c_i\|_F^2}{\sum_j \|c_j\|_F^2} = \frac{e_i}{\sum_j e_j} = \alpha_i = \frac{E_i\,\mathrm{ef}_k(i)}{\sum_j E_j\,\mathrm{ef}_k(j)}.
$
Thus, deciding \emph{which singular directions to retain} implicitly fixes \emph{what fraction of the merged update each expert delivers}. We term this \emph{supply-determined allocation}: the heterogeneity of $\|\delta_i\|_F$ propagates directly to the budget split, modulated only by each update's spectral concentration ($\mathrm{ef}_k(i)$).}

The resulting allocation is highly uneven: across our pool, delivered shares range from
$4.51\%$ for tool use to $39.62\%$ for embodied control, an $8.8\times$ gap. Recovery broadly follows the same ordering
(\Cref{fig:budget-recovery}): the least-budgeted experts recover worst, while the largest delivered share corresponds to the strongest recovery.
To test this more directly, we vary the delivered share assigned to each expert while keeping the expert pool fixed.
Delivered share and recovery tend to move together (\Cref{fig:dose}).
At the same time, the marginal return of additional budget is not constant across domains. Extra budget yields large recovery gains when a domain remains far below its own expert, but little gain once recovery is already near saturation. 
Both regimes are visible in \Cref{fig:dose}: table reasoning improves across the full range of budget we assign to it, whereas embodied control tolerates a substantial budget reduction before its recovery changes appreciably. 
This reframes RLVR expert merging as an allocation problem. Once updates are represented spectrally, the key decision is not only which directions to retain, but how much delivered energy each expert should receive. Delivered energy is thus a strong predictor of domain-wise behavior, while the value of that energy is domain-dependent. 
DESA is designed to address exactly this mismatch.

%% file: sec/4_method.tex
\section{DESA: Delivered-Energy Spectral Allocation}
\label{sec:method}

The analysis in~\Cref{sec:analysis} reframes RLVR expert merging as a budget-allocation problem in spectral space. DESA follows the standard shared spectral construction, but replaces its implicit supply-determined allocation with an explicit expert-level reallocation rule.


\subsection{Shared spectral frame}\label{sec:sharedframe}
For each weight tensor, let  \(\bm{\delta}_i = \bm \theta_i- \bm \theta_0\) denote expert $i$’s task vector on that tensor.
We compute a rank-\(k\) truncated SVD:
\begin{equation}
\bm\delta_i \approx \bm U_i \operatorname{diag}(\bm\sigma_i)  \bm V_i,
\end{equation}
and concatenate the retained factors across experts:
\(\bm U = [\bm U_1|\cdots|\bm U_N]\), \(\bm V = [\bm V_1;\cdots;\bm V_N]\) and \(\bm s = [\bm \sigma_1;\cdots;\bm \sigma_N]\),
where \(|\) and \(;\) denote horizontal and vertical concatenation, respectively, so that
\(\bm U\in\mathbb{R}^{m\times r}\) and \(\bm V\in\mathbb{R}^{r\times n}\) with \(r=kN\).
After concatenating, we index the retained singular triplets by a global atom index $a \in \{1,\dots,r\}$. Each atom corresponds to a rank-1 component $s_a \bm u_a \bm  v_a^\top$, and $\mathrm{block}(a)$ denotes the expert from which that atom originates.

As in prior spectral merging, the concatenated directions are not mutually orthogonal because each expert is decomposed independently. We therefore form the left and right Gram matrices
$
\bm G_u = \bm U^\top\bm  U, \bm G_v =\bm  V \bm V^\top,
$
and construct shared orthogonal frames via the polar factors
$
\widetilde{\bm{U}} = \bm U \bm G_u^{-1/2},
\widetilde{\bm{V}} = \bm{G}_v^{-1/2} \bm V.
$
Here the two normalizations are intentionally asymmetric: \(\bm U\) is orthogonalized by right multiplication and \(\bm V\) by left multiplication, so that \(\widetilde{\bm{U}}^\top \widetilde{\bm{U}} = \bm I\) and \(\widetilde{\bm{V}} \widetilde{\bm{V}}^\top = \bm I\).
These frames define the common spectral basis in which the merged update is reconstructed. Up to this point, DESA follows the standard TSV-style pooled spectral geometry; our contribution lies in how the retained spectral energy is allocated across experts once this shared frame has been formed.

\begin{algorithm}[t]
\caption{DESA: Delivered-Energy Spectral Allocation}
\label{alg:desa}
\begin{algorithmic}[1]
\Require $\bm \theta_0$, $\{\bm \theta_i\}_{i=1}^N$, $k$, $\beta$, $\{\phi_i\}_{i=1}^N$, $s_c$
\State $\bm \delta_i \gets \bm \theta_i - \bm \theta_0$, $\ \bm \delta_i \approx \bm U_i \,\mathrm{diag}(\bm \sigma_i)\, \bm V_i$ (rank $k$) $\ \forall i$
\State Pool $\bm U \gets [\bm U_1 \mid \cdots \mid \bm U_N]$, $\bm V \gets [\bm V_1; \cdots; \bm V_N]$, $\bm{s} \gets [\bm{\sigma}_1; \cdots; \bm{\sigma}_N]$
\State $\bm{G}_u \gets \bm{U}^\top \bm{U}$, $\bm{G}_v \gets \bm{V}\bm{V}^\top$, $\widetilde{\bm{U}} \gets \bm{U}\bm{G}_u^{-1/2}$, $\widetilde{\bm{V}} \gets \bm{G}_v^{-1/2}\bm{V}$
\State $e_i \gets \sum_{a:\mathrm{block}(a)=i} s_a^2 \ \forall i$
\State $\alpha_i \gets e_i/\sum_j e_j$, $u_i \gets e_i^{\,1-\beta}$, $\mathrm{floorfrac}_i \gets \phi_i \alpha_i \ \forall i$
\State $\bm{t} \gets \mathrm{CLAMPRENORM}(\bm{u}, \mathrm{floorfrac})$  \hfill (Algorithm~\ref{alg:clamp-renorm})
\State $s_a^{\mathrm{alloc}} \gets \sqrt{t_{\mathrm{block}(a)} / e_{\mathrm{block}(a)}}\, s_a \ \forall a$
\State $\bm{s}^{\mathrm{alloc}} \gets (\|\bm{s}\|_2/\|\bm{s}^{\mathrm{alloc}}\|_2)\, \bm{s}^{\mathrm{alloc}}$
\State $\bm{\Delta}_{\mathrm{DESA}} \gets \widetilde{\bm{U}}\, \mathrm{diag}(\bm{s}^{\mathrm{alloc}})\, \widetilde{\bm{V}}$
\State \Return $\bm{\theta}_{\mathrm{merge}} \gets \bm{\theta}_0 + s_c \cdot \bm{\Delta}_{\mathrm{DESA}}$
\end{algorithmic} 
\end{algorithm}

\subsection{Expert-level spectral allocation}
\label{sec:alloc}

In TSV, the retained singular values are used unchanged, so the expert-level
budget is exactly the retained spectral energy supplied by each expert. Let $B_i = \{a : \mathrm{block}(a) = i\}$ denote the subset of indices originating from expert $i$, and define:
\begin{equation}
    {e}_i:=\sum_{a\in \gB_i}s_a^2, \qquad 
    \alpha_i:=\frac{{e}_i}{\sum_j {e}_j}.
\label{eq:paid}
\end{equation}
Collecting these quantities across experts gives the retained-energy vectors $\ve = (e_1,\dots,e_N)$ and the corresponding TSV share vector $\boldsymbol{\alpha} = (\alpha_1,\dots,\alpha_N)$.
As shown in \Cref{sec:3.2}, TSV uses the fixed expert-level allocation $\bm{t} = \bm{e}$. 
For RLVR experts,
this supply-determined allocation can be highly uneven and strongly affects
domain-wise recovery. DESA keeps the shared spectral frame unchanged and replaces
this fixed rule with an explicit expert-level reallocation.

We first define a reference allocation $u_i$ through an equalization exponent
$\beta\ge 0$:
\begin{equation}
u_i:={e}_i^{\,1-\beta},
\qquad
M:=\sum_i u_i,
\label{eq:ref}
\end{equation} where $\bm{u} = (u_1,\dots,u_N)$ denote the resulting reference-allocation vector.
\revised{The power-law form of $u_i$ emerges naturally as the unique solution to an entropy-regularized allocation problem~\citep{bierkens2014explicit} over the probability simplex $\Delta_N = \{q \in \mathbb{R}^N_{\ge 0} : \sum_{i=1}^N q_i = 1\}$:
\begin{equation} \label{eq:entroy}
        q^* = \arg\max_{q \in \Delta_N} \Big\{ H(q) + (1-\beta) \sum_i q_i \log \alpha_i \Big\}, \qquad H(q) = -\sum_i q_i \log q_i,
\end{equation}
where $q^*_i = u_i / M$ is the normalized reference share (see Appendix~\ref{sec:app-closeform} for the derivation). This objective provides a clear variational interpretation: Shannon entropy $H(q)$ regularizes the allocation toward uniformity to prevent over-concentration, while the linear tilt $\sum_i q_i \log \alpha_i$ rewards alignment with the spectral supply, with $\beta$ governing their trade-off. Thus, $\beta = 0$ recovers supply-proportional allocation, $\beta = 1$ yields uniform allocation, and $\beta > 1$ actively favors under-supplied experts.
Moreover, the total mass $M$ serves purely as a notation to express the floor constraints in~\Cref{eq:desa-program}.
}

DESA can further impose retention floors. Let
$\phi_i\in[0,1)$ specify the minimum fraction of each expert's TSV share that must be retained.
We then define the target expert-level allocation as:
\begin{equation}
\bm t^\star
=
\operatorname*{arg\,min}_{\bm t\in\mathcal{C}} D(\bm t\,\Vert\,\bm u),
\qquad
\mathcal{C}
=
\Big\{
\bm t\in\mathbb{R}^N_{>0}
:\;
\sum_i t_i=M,\ \
t_i\ge \phi_i \,\alpha_i\,M
\Big\},
\label{eq:desa-program}
\end{equation}
where
$
D(\bm t\Vert\bm  u)=\sum_i\Big(t_i\log\frac{t_i}{u_i}-t_i+u_i\Big)
\label{eq:gkl}
$
is the generalized Kullback--Leibler divergence. 
This makes the roles of the two controls explicit: $\beta$ specifies the reference split we would like,
while $\phi_i$ sets lower bounds on how much of each expert’s TSV allocation must be preserved.

The feasible set $\mathcal{C}$ is always nonempty, since the total mass required by the floors is
$\sum_i \phi_i \,\alpha_i\, M < \sum_i \alpha_i \, M= M$. Moreover, the solution of
\Cref{eq:desa-program} has the closed form:
\begin{equation}
t^\star_i
=
\max\big(\phi_i\,\alpha_i\,M,\ \lambda u_i\big),
\label{eq:waterfill}
\end{equation}
where $\lambda>0$ is the unique scalar chosen so that
$\sum_i t^\star_i=M$. Appendix~\ref{sec:app-closeform} gives the short KKT derivation~\citep{ghojogh2021kkt}.
Thus, experts whose reference allocation falls below
their floor are clamped to that floor, and the remaining budget is distributed
proportionally to $\bm u$ over the unconstrained experts.
Algorithm~\ref{alg:clamp-renorm} implements this clamp-and-renormalize
projection.
This also recovers TSV as a special case: when $\beta=0$ and $\bm \phi=\bm0$, we have $\bm u=\bm{e}$ and hence $\bm t^\star=\bm{e}$.
\revised{Table~\ref{tab:energy_summary} summarizes how the allocated budget $t_i^\star$ relates to the supplied, retained, and delivered energy quantities across the merging pipeline (see~\Cref{tab:appendix-symbols} for full accounting details).
\begin{table}[t]\color{black}
\centering
\caption{\color{black}Summary of the four energy and budget quantities across the merging pipeline.}
\label{tab:energy_summary}
\small
\setlength{\tabcolsep}{2.8pt} 
\resizebox{\textwidth}{!}{
\begin{tabular}{@{}llll@{}}
\toprule
\textbf{Symbol} & \textbf{Normalized Share} & \textbf{Name} & \textbf{Defined as} \\
\midrule
$E_i = \|\delta_i\|_F^2$ & - & \textbf{supplied} energy & Expert $i$'s whole displacement, before truncation \\
$e_i = \sum_{a\in B_i} s_a^2$ & $\alpha_i = \frac{e_i}{\sum_j e_j}$ & \textbf{retained} energy & The part surviving rank-$k$ truncation; $e_i = E_i\,\mathrm{ef}_k(i)$ \\
$t^\star_i$ & $t^\star_i / M$ & \textbf{allocated} budget & DESA's target for expert $i$, Eqs.~(\ref{eq:entroy})--(\ref{eq:desa-program}) \\
$\|c_i\|_F^2$ & $\mathrm{share}_i = \frac{\|c_i\|_F^2}{\sum_j \|c_j\|_F^2}$ & \textbf{delivered} energy & Expert-attributed energy actually present in $\Delta_m$ \\
\bottomrule
\end{tabular}
}
\end{table}
}

\revised{
Finally, DESA converts the expert-level target budgets $t^\star$ back into atom-level coefficients $s^{\mathrm{alloc}}_a$. To reallocate budget \emph{across} experts without distorting the relative importance of singular directions \emph{within} each expert, we scale all atoms $a \in B_i$ from expert $i$ by a single block-wise factor $\rho_i > 0$, i.e., $s^{\mathrm{alloc}}_a = \rho_i s_a$. Since spectral energy in the shared orthogonal frame is quadratic in the singular values, matching expert $i$'s rescaled block energy to its target budget $t^\star_i$ requires $\sum_{a \in B_i} (\rho_i s_a)^2 = \rho_i^2 e_i = t^\star_i$. Solving for $\rho_i = \sqrt{t^\star_i / e_i}$ uniquely yields:
\begin{equation}
s^{\text{alloc}}_a
=
\sqrt{
\frac{t^\star_{\mathrm{block}(a)}}{{e}_{\mathrm{block}(a)}}
}\; s_a .
\label{eq:alloc}
\end{equation}
This block-wise rescaling realizes the target allocation $t^\star$ across experts while strictly preserving the relative spectral structure within each expert (formalized in~\Cref{prop:final-renorm}, Appendix~\ref{sec:app-renorm}).}

\subsection{Energy preservation and final operator}
\label{sec:energy-preserve}
The reallocation in~\Cref{sec:alloc} changes how spectral energy is distributed across experts, but it should not change the total update magnitude. 
DESA therefore applies a final global renormalization to the atom coefficients $ \bm s^{\mathrm{alloc}}$ so
that their $\ell_2$ norm matches that of the retained singular-value pool, $\|\bm s^{\mathrm{alloc}}\|_2 = \|\bm s\|_2$.
This final normalization applies one common global factor to all expert blocks, so it preserves the
relative allocation determined by $\bm t^\star$ while restoring the total retained spectral norm. Because
$\widetilde{\bm{U}}$ and $\widetilde{\bm{V}}$ are orthogonal frames in the sense above, this implies
$
\|\bm \Delta_{\mathrm{DESA}}\|_F = \|\bm s^{\mathrm{alloc}}\|_2 = \|\bm s\|_2.
$
Hence $\beta$ and $\bm \phi$ govern the relative allocation of spectral energy across experts, while a
final scalar $s_c$ controls the overall merge strength.

The merged update for the tensor is:
\begin{equation}
\bm \Delta_{\text{DESA}}
=
\widetilde{\bm{U}} \operatorname{diag}(\bm s^{\text{alloc}})\widetilde{\bm{V}},
\qquad
\bm \theta_{\text{merge}} = \bm \theta_0 + s_c \cdot \bm \Delta_{\text{DESA}}.
\end{equation}

Overall, DESA differs from prior spectral merging in one key respect: it keeps the shared pooled spectral frame, but replaces the default supply-determined allocation of spectral energy with an explicit expert-level allocation rule. This is particularly well matched to RLVR experts, whose task vectors are highly heterogeneous in energy and whose downstream recovery is sensitive to how merge budget is distributed across experts.


%% file: sec/5_experiment.tex
\section{Experiments}
\label{sec:experiment}
{\input{table/llm_main_recovery.tex}}

\subsection{Experimental Setup}

\paragraph{Expert Pools and Merging Benchmarks.}

We evaluate across two independent settings, one language and one vision-language. In each setting, every
expert is RLVR-trained from the same shared $\bm \theta_0$.
For the language setting, we build upon {Qwen2.5-7B-Instruct}~\citep{qwen25technicalreport} with
five experts, one per domain: tabular reasoning~\citep{yang2025table}, tool use~\citep{qian2025toolrl}, embodied agent~\citep{feng2025group}, medical~\citep{liu2025beyond}, and mathematics.
For the vision-language setting, we build upon {OneThinker-SFT}~\citep{feng2026onethinker} and train 4 experts in spatial reasoning, video object localization, temporal grounding, and mathematics.
Training details of each expert and merging benchmark details for each domain are in the Appendix~\ref{sec:app-eval-metrics}.

\paragraph{Compared Baselines.}
We use the MergeKit~\citep{mergekit} to implement all the baselines and
compare our method with Iso-C~\citep{marczak2025no}, TSV~\citep{gargiulo2025task}, RAM~\citep{yuan2026behavior}, SCE~\citep{wan2025fusechat}, TIES~\citep{yadav2023ties}, ISO-Merger~\citep{zhu2026iso}, Task Arithmetic~\citep{ilharco2022editing}, DARE~\citep{DARE}, Breadcrumbs~\citep{davari2024model}, DARE-TIES~\citep{DARE}, DELLA~\citep{deep2024della}, linear average, Karcher mean~\citep{wang2026functionality}, MultiSLERP, and Model Stock~\citep{jang2024model}.


\subsection{EXPERIMENTAL RESULTS}

\Cref{tab:llm-main-rec,tab:vlm-main-rec} show that DESA consistently achieves the best overall merging performance across both the language and vision-language RLVR expert pools. In the language setting, DESA obtains the highest average accuracy (68.62\%) and mean recovery (82.29\%), outperforming prior spectral methods such as TSV~\citep{gargiulo2025task} and Iso-Merger~\citep{zhu2026iso}, as well as sparsification- and linear-based baselines. Its gains are especially pronounced on tabular reasoning and tool use, where recovery improves substantially, demonstrating that explicit expert-level energy reallocation effectively safeguards underserved expert capabilities. In the vision-language setting, DESA again ranks first, reaching 57.34\% average accuracy and 114.70\% average recovery, outperforming all baselines including joint RL training. 
We attribute recoveries above 100\% to positive cross-expert transfer, where complementary multimodal capabilities reinforce each other.
Overall, these results support our central claim: for RLVR experts, merge quality depends not only on retaining spectral directions, but crucially on allocating delivered energy across experts appropriately.

{\input{table/vlm_main_recovery.tex}}

\subsection{Ablation Study and Further Analysis}

\begin{figure}[h]
  \centering
  \begin{subfigure}[t]{0.32\textwidth}
    \includegraphics[width=\linewidth]{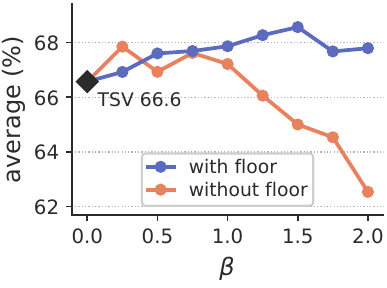}
       \phantomsubcaption\label{fig:abl-beta-macro}
  \end{subfigure}\hfill
  \begin{subfigure}[t]{0.32\textwidth}
    \includegraphics[width=\linewidth]{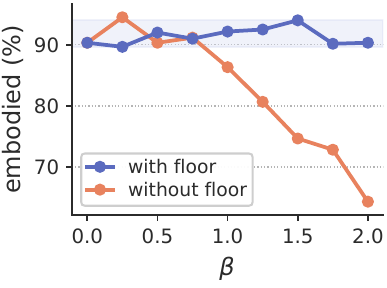}
     \phantomsubcaption\label{fig:abl-beta-emb}
  \end{subfigure}\hfill
  \begin{subfigure}[t]{0.32\textwidth}
    \includegraphics[width=\linewidth]{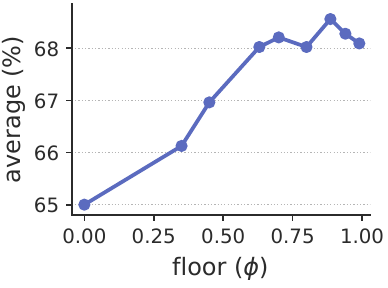}
       \phantomsubcaption \label{fig:abl-phi}
  \end{subfigure}
  \vspace{-20pt}
  \caption{\textbf{Effect of the equalization strength and the retention floor.} (a) Macro average versus $\beta$. (b) Embodied score versus $\beta$. (c) Macro average versus $\phi_{emb}$ at fixed $\beta$. Moderate equalization improves performance, and the retention floor makes stronger equalization more robust.}
  \label{fig:beta_floor} \vspace{-2pt}
\end{figure}

\textbf{Retention floors safeguard aggressive equalization.}
\Cref{fig:beta_floor} examines DESA's two allocation controls through one-dimensional sweeps. \Cref{fig:abl-beta-macro,fig:abl-beta-emb} vary the equalization strength $\beta$ with and without the retention floor, while Figure~\ref{fig:abl-phi} sweeps the embodied floor $\phi_{emb}$ at a fixed $\beta=1.5$. The results show that $\beta$ is an effective control knob: moving away from TSV's supply-determined split improves performance over a substantial range, and moderate equalization yields a noticeably higher macro average than TSV~\citep{gargiulo2025task}.

At the same time, the benefit of stronger equalization depends on protection against excessive drawdown. Without a floor, performance improves only under moderate equalization and rapidly degrades as $\beta$ becomes large. 
With the floor enabled, the macro average varies more smoothly across the full sweep, allowing stronger equalization to remain effective and peak at a larger $\beta$.
\Cref{fig:abl-beta-emb} illustrates this stabilizing effect on the embodied domain, whose score drops sharply without protection but remains within a robust, narrow band once floored. 
\Cref{fig:abl-phi} confirms this from the floor perspective: increasing the embodied floor lifts performance from the no-floor setting and then saturates once the vulnerable domain is protected. Overall, $\beta$ controls how aggressively DESA equalizes expert budgets, while the floor ensures that this equalization remains reliably usable.

\begin{wrapfigure}{r}{0.5\textwidth}
  \centering \small 
    \captionsetup{type=table} \vspace{-5pt}
   \caption{Budget-allocation comparison under a shared spectral frame. Uniform allocation is beneficial, but remains suboptimal relative to DESA.}
  \label{tab:uniform-ablation}
  \begin{tabular}{lcccc}
  \toprule
  \textbf{Method} & \textbf{$\beta$} & \textbf{Floor}  & \textbf{Average} & \textbf{$\Delta$} \\
  \midrule
  TSV                & $0$   & \ding{55} & $66.57$ &-\\
  Uniform & $1$   & \ding{55} & $67.21$ &\textcolor{mygreen}{0.64 $\uparrow$}\\
  DESA (ours)     & $1.5$ & \ding{51}  & $\mathbf{68.62}$ &\textbf{\textcolor{mygreen}{2.05 $\uparrow$}} \\
  \bottomrule
  \end{tabular} \vspace{-3pt}
\end{wrapfigure}

\textbf{Uniform allocation improves performance but remains suboptimal.}
\Cref{tab:uniform-ablation} compares three operators that share the same TSV spectral frame, differing solely in how retained energy is partitioned among experts. Replacing TSV's supply-determined allocation with a uniform target improves the macro average (from 66.57\% to 67.21\%), showing that the default TSV split is not optimal for RLVR experts. However, uniform allocation still trails DESA (68.62\%). This performance gap indicates that equalizing expert budgets helps but is insufficient: effective allocation must also account for asymmetric sensitivity across experts, which DESA does through stronger equalization with a retention floor.

\textbf{Delivered share broadly tracks domain recovery.}
\Cref{fig:share-recovery} relates changes in delivered share to changes in recovered headroom across the evaluated configurations from the $\beta$-sweep and the floor sweep. Each point corresponds to an expert-axis pair, evaluated relative to the TSV reference. 
The relationship is strongly monotonic across expert-axis pairs, with a Spearman correlation of $\rho=+0.917$: increasing an expert's delivered share tends to recover more headroom, particularly when recovery is far from saturation. 
Embodied control exhibits a weaker correlation, consistent with near-saturation at higher delivered shares, where moderate budget reductions incur little performance loss.
This empirical evidence supports DESA’s core premise that task-specific performance is strongly influenced by delivered budget.

\textbf{Per-expert view under a fixed budget.}
\Cref{fig:app-reallocation} compares plain TSV ($\beta = 0$, no floor) and DESA
($\beta = 1.5$, with floor) at the same global scale $s_c = 1.0$, which yields an identical total merged-update norm. Under this fixed-budget setting, differences between the two
methods reflect reallocation across experts. 
DESA effectively shifts budget from experts over-supplied by TSV’s default split to under-served ones: tabular reasoning gains 14.8\% in delivered share and tool use gains 19.5\%, whereas mathematics, medical, and embodied control concede 15.6\%, 14.2\%, and 4.5\%, respectively.
This reallocation yields substantive gains: tabular reasoning accuracy rises from 70.9\% to 76.5\%, tool use improves from 55.5\% to 58.4\%, and the overall macro average increases from 66.57\% to 68.56\% under the same total budget.

Embodied control serves as an informative case study. While its delivered share falls by $4.5\%$, its
accuracy still rises from $90.3$\% to $94.0$\%, indicating that it is not budget-limited in this range. This observation directly elucidates the design rationale of the retention floor: 
DESA reallocates budget aggressively where extra energy yields high marginal returns, while the retention floor prevents donor experts from being drawn down past their tolerance thresholds into performance collapse.

\begin{wrapfigure}{r}{0.5\textwidth}
    \centering \small     \vspace{-13pt}
\captionsetup{type=table}
\caption{Ablation of the final renormalization.}
  \label{tab:abl-final-norm}
\begin{tabular}{lcc}
  \toprule
  \textbf{Configuration} & $\lVert\bm\Delta\rVert_F$ & \textbf{Accuracy} \\
  \midrule
  w/ renorm          & $4.88$                    & $68.62$          \\
  w/o renorm      & $180.63$\;($37.0\times$)  & $4.08$         \\
  \bottomrule
\end{tabular} \vspace{-5pt}
\end{wrapfigure}
\textbf{Final renormalization is essential for stable merging.}
\Cref{tab:abl-final-norm} shows that the final renormalization after the expert-level reallocation in \Cref{eq:alloc} is necessary for stability. Removing it increases the merged displacement from 4.88 to 180.63 in Frobenius norm (37.0$\times$) and collapses the macro average from 68.62 to 4.08. This indicates that reallocating spectral energy across experts can substantially inflate the overall merge magnitude, so a final renormalization is needed to restore a controlled update scale.




\begin{minipage}[t]{0.45\textwidth}
      \centering 
  \includegraphics[width=0.7\linewidth]{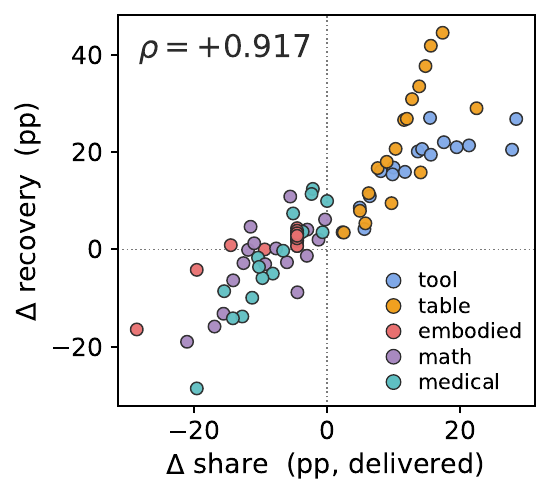}
  \captionof{figure}{\small Delivered-share change versus recovered-headroom change. Each point is an expert-axis pair relative to the TSV reference.}
  \label{fig:share-recovery}
\end{minipage}
\hfill 
\begin{minipage}[t]{0.54\textwidth}
    \centering
\includegraphics[width=0.8\linewidth]{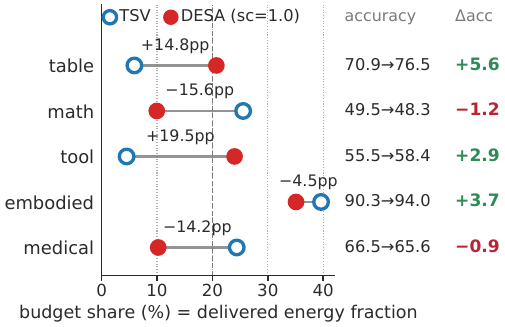}
\captionof{figure}{\small Per-expert view of fixed-budget reallocation.
At the same global scale and total merged-update norm, DESA redistributes delivered energy across experts relative to TSV. 
}
\label{fig:app-reallocation}  
\end{minipage}

%% file: table/llm_main_recovery.tex
\begin{table*}[t]
\centering
\small 
\caption{\textbf{Results on merging five RLVR language experts.} We report task accuracy on each domain and recovery relative to the corresponding oracle expert, where 100\% means matching that expert's gain over the shared base model. DESA achieves the best overall performance, improving both average accuracy and mean recovery over prior merging baselines. The low embodied score of the SFT is mainly caused by weak instruction-following, leading to many format-check failures.}
\label{tab:llm-main-rec}\setlength{\tabcolsep}{2pt}
\begin{tabular}{l ccccc c  ccccc c}
\toprule
\multirow{2}{*}{\textbf{Method}} & \multicolumn{6}{c}{\textbf{Accuracy}} & \multicolumn{6}{c}{\textbf{Recovery (\%)}} \\
\cmidrule(lr){2-7}\cmidrule(lr){8-13}
 & \textbf{Table} & \textbf{Math} & \textbf{Tool} & \textbf{Emb} & \textbf{Med} & \textbf{Average} & \textbf{Table} & \textbf{Math} & \textbf{Tool} &\textbf{Emb} & \textbf{Med} & \textbf{Average} \\
\midrule
SFT Base & 63.37 & 42.89 & 47.46 & 1.50 & 60.62 & 43.17 & 0.00 & 0.00 & 0.00 & 0.00 & 0.00 & 0.00 \\
\textit{Oracle} & 78.18 & 52.10 & 61.06 & 96.67 & 67.26 & 71.05 & 100.00 & 100.00 & 100.00 & 100.00 & 100.00 & 100.00 \\
\midrule
Average & 73.28 & 46.68 & 50.64 & 62.83 & 63.59 & 59.41 & 66.92 & 41.18 & 23.38 & 64.45 & 44.75 & 48.14 \\
TA & 64.55 & 43.64 & 39.42 & \underline{94.83} & \textbf{68.19} & 62.13 & 7.92 & 8.19 & $-59.12$ & \underline{98.07} & \textbf{114.05} & 33.82 \\
TIES & 68.88 & 49.39 & 51.18 & 91.83 & 67.04 & 65.66 & 37.16 & 70.60 & 27.35 & 94.92 & 96.70 & 65.35 \\
DARE & 64.90 & 43.02 & 39.48 & {94.67} & 67.62 & 61.94 & 10.29 & 1.42 & $-58.68$ & {97.90} & 105.45 & 31.28 \\
DARE-TIES & 64.13 & 41.22 & 37.17 & 94.50 & 68.16 & 61.04 & 5.15 & $-18.09$ & $-75.66$ & 97.72 & 113.62 & 24.55 \\
Breadcrumbs & 64.22 & 43.23 & 39.81 & 93.67 & \underline{68.17} & 61.82 & 5.69 & 3.66 & $-56.25$ & 96.85 & \underline{113.82} & 32.75 \\
DELLA  & 63.92 & 41.14 & 35.99 & 94.33 & 68.09 & 60.69 & 3.67 & $-18.93$ & $-84.34$ & 97.55 & 112.55 & 22.10 \\
Model Stock & 64.32 & 42.79 & 45.81 & 3.67 & 60.73 & 43.46 & 6.38 & $-1.08$ & $-12.13$ & 2.28 & 1.57 & $-0.60$ \\
MultiSLERP & 71.77 & 46.37 & 50.36 & 49.83 & 63.09 & 56.29 & 56.72 & 37.82 & 21.32 & 50.79 & 37.24 & 40.78 \\
SCE & 69.28 & \underline{49.69} & 50.76 & 91.83 & 67.57 & 65.83 & 39.89 & \underline{73.87} & 24.26 & 94.92 & 104.74 & 67.54 \\
TSV & 70.94 & 49.51 & 55.52 & 90.33 & 66.53 & 66.57 & 51.12 & 71.89 & 59.26 & 93.34 & 89.05 & 72.93 \\
Iso-C & \underline{74.08} & 48.43 & \underline{56.68} & 90.83 & 65.76 & \underline{67.16} & \underline{72.32} & 60.16 & \underline{67.79} & 93.87 & 77.49 & \underline{74.33} \\
Karcher mean & 73.00 & 45.16 & 51.86 & 49.00 & 63.33 & 56.47 & 64.98 & 24.67 & 32.35 & 49.91 & 40.85 & 42.55 \\
RAM & 70.48 & 49.38 & 51.74 & 91.33 & 66.64 & 65.92 & 47.98 & 70.50 & 31.47 & 94.40 & 90.75 & 67.02 \\
RAM+ & 70.12 & 49.01 & 52.09 & 91.33 & 66.83 & 65.88 & 45.55 & 66.43 & 34.04 & 94.40 & 93.58 & 66.80 \\
ISO-Merger & 67.41 & 48.39 & 48.29 & 92.83 & 67.99 & 64.98 & 27.23 & 59.71 & 6.10 & 95.97 & 111.04 & 60.01 \\
\midrule
\rowcolor{Light}
\textbf{DESA (ours)} & \textbf{74.44} & \textbf{49.83} & \textbf{57.06} & \textbf{95.00} & 66.76 & \textbf{68.62} & \textbf{74.74} & \textbf{75.31} & \textbf{70.59} & \textbf{98.25} & 92.54 & \textbf{82.29} \\
\bottomrule
\end{tabular}
\vspace{-4pt}
\end{table*}

%% file: table/vlm_main_recovery.tex
\begin{table*}[t]
\centering
\small \setlength{\tabcolsep}{3.5pt}
\caption{\textbf{Results on merging RLVR vision-language experts.} DESA achieves the best overall performance, obtaining the highest accuracy and recovery among all compared methods.}
\label{tab:vlm-main-rec}
\begin{tabular}{l cccc c  cccc c}
\toprule
\multirow{2}{*}{\textbf{Method}} & \multicolumn{5}{c}{\textbf{Accuracy}} & \multicolumn{5}{c}{\textbf{Recovery (\%)}} \\
\cmidrule(lr){2-6}\cmidrule(lr){7-11}
 & \textbf{Spatial} & \textbf{Video} & \textbf{Temporal} & \textbf{Math} & \textbf{Average} & \textbf{Spatial} & \textbf{Video} & \textbf{Temporal} & \textbf{Math} & \textbf{Average} \\
\midrule
SFT Base& 40.80 & 37.28 & 31.94 & 66.06 & 44.02 & 0.00 & 0.00 & 0.00 & 0.00 & 0.00 \\
\textit{Oracle}& 47.02 & 59.04 & 46.73 & 73.38 & 56.54 & 100.00 & 100.00 & 100.00 & 100.00 & 100.00 \\
Joint GRPO & 46.42 & 57.69 & 45.31 & 68.55 & 54.49 & 90.35 & 93.77 & 90.38 & 34.09 & 77.14 \\
\midrule
Average & 43.42 & 43.46 & 41.57 & 68.72 & 49.29 & 42.07 & 28.38 & 65.13 & 36.36 & 42.98 \\
TA& {47.03} & 58.98 & 43.53 & 71.88 & 55.35 & 100.16 & 99.72 & 78.34 & 79.55 & 89.44 \\
TIES & 44.22 & 58.81 & 45.89 & 69.72 & 54.66 & 54.88 & 98.94 & 94.32 & 50.00 & 74.53 \\
DARE & \underline{47.21} & 58.95 & 43.42 & 71.05 & 55.16 & \underline{103.00} & 99.59 & 77.62 & 68.18 & 87.10 \\
DARE-TIES & 47.00 & 58.87 & 43.25 & \underline{72.88} & \underline{55.50} & 99.63 & 99.22 & 76.47 & \underline{93.18} & \underline{92.13} \\
Breadcrumbs & 46.81 & 58.84 & 42.89 & 70.22 & 54.69 & 96.52 & 99.08 & 74.01 & 56.82 & 81.61 \\
DELLA & 46.61 & 58.91 & 42.69 & 70.22 & 54.61 & 93.30 & 99.40 & 72.71 & 56.82 & 80.56 \\
Model Stock & 40.68 & 38.80 & 33.07 & 65.72 & 44.57 & $-1.93$ & 6.99 & 7.62 & $-4.55$ & 2.03 \\
MultiSLERP & 44.12 & 44.22 & 42.39 & 68.05 & 49.69 & 53.27 & 31.85 & 70.68 & 27.27 & 45.77 \\
SCE & 44.50 & \underline{59.02} & 45.91 & 70.72 & 55.04 & 59.49 & \underline{99.93} & 94.48 & 63.64 & 79.38 \\
TSV & 45.73 & 55.61 & \underline{46.37} & 69.72 & 54.36 & 79.26 & 84.23 & \underline{97.57} & 50.00 & 77.76 \\
Iso-C & 45.87 & 54.05 & {46.35} & 71.21 & 54.37 & 81.46 & 77.06 & {97.43} & 70.45 & 81.60 \\
Karcher mean & 43.88 & 46.05 & 43.25 & 68.72 & 50.48 & 49.52 & 40.31 & 76.45 & 36.36 & 50.66 \\
RAM & 44.71 & 58.72 & 45.99 & 71.55 & 55.24 & 62.86 & 98.53 & 94.97 & 75.00 & 82.84 \\
RAM+ & 44.69 & 58.62 & 45.91 & 71.21 & 55.11 & 62.54 & 98.09 & 94.48 & 70.45 & 81.39 \\
ISO-Merger & 45.89 & \textbf{59.10} & 45.52 & 69.88 & 55.10 & 81.73 & \textbf{100.28} & 91.84 & 52.27 & 81.53 \\
\midrule
\rowcolor{Light}
\textbf{DESA (ours)} & \textbf{49.61} & 58.32 & \textbf{46.40} & \textbf{75.04} & \textbf{57.34} & \textbf{141.58} & 96.70 & \textbf{97.77} & \textbf{122.73} & \textbf{114.70} \\
\bottomrule \vspace{-20pt}
\end{tabular}
\end{table*}

%% file: sec/6_conclusion.tex
\section{Conclusion}
\label{sec:conclusion}

In this work, we study model merging for RLVR-trained experts through the lens of energy allocation. We show that RLVR task vectors exhibit two key properties: apparent sparsity under low precision and pronounced update energy heterogeneity.
Consequently, coordinate-based heuristics break down under quantization-induced sparsity, while spectral methods suffer from their default supply-determined nature, turning energy heterogeneity into severely unbalanced recovery. 
To resolve this dilemma, we propose DESA, a spectral merging method that explicitly governs delivered energy across experts through controlled budget equalization and capability-protecting retention floors. Across both language and multimodal RLVR pools, DESA consistently outperforms existing baselines, suggesting that explicit budget allocation is a key ingredient for post-RL expert merging.

%% file: sec/x_appendix_A.tex
\appendix
\section{Method Details and Theoretical Properties}
\subsection{Symbols and Energy Accounting}
\label{app:symbols-energy-accounting}

\Cref{sec:31notation} of the main text introduces the shared-base merging setting and the basic notation for task vectors, delivered budget, and recovery. 
To avoid ambiguity in the proofs below, \Cref{tab:appendix-symbols} summarizes the main symbols used in  DESA. 
We emphasize in particular the distinction between full task-vector energy, retained spectral energy, target allocated energy, and delivered energy after reconstruction.

\begin{table}[h]
\centering
\small
\caption{Symbols used in the shared spectral frame and energy accounting. Unless otherwise specified, all quantities are defined at the tensor level.}
\label{tab:appendix-symbols}
\begin{tabular}{p{0.25\linewidth} p{0.70\linewidth}}
\toprule
\textbf{Symbol} & \textbf{Meaning} \\
\midrule
$\bm{\theta}_0$ & Shared base model from which all experts are trained. \\
$\bm{\theta}_i$ & Parameters of expert $i$. \\
$\bm{\delta}_i = \bm{\theta}_i - \bm{\theta}_0$ & Task vector of expert $i$. \\
$N$ & Number of experts in the pool. \\
$m,n$ & Shape of the current mergeable weight tensor. \\
$k$ & Retained rank per expert on the current tensor. \\
$\bm{U}_i, \bm{\sigma}_i, \bm{V}_i$ & Rank-$k$ truncated SVD factors of expert $i$'s tensor-level task vector, $\bm{\delta}_i \approx \bm{U}_i \operatorname{diag}(\bm{\sigma}_i) \bm{V}_i$. \\
$\bm{U}, \bm{V}, \bm{s}$ & Pooled left factors, right factors, and singular values formed by concatenating the retained factors of all experts. \\
$a$ & Index of one pooled spectral atom. \\
$\mathrm{block}(a)$ & Expert from which pooled atom $a$ originates. \\
$\bm{G}_u = \bm{U}^\top \bm{U}$ & Left Gram matrix of pooled factors. \\
$\bm{G}_v = \bm{V} \bm{V}^\top$ & Right Gram matrix of pooled factors. \\
$\widetilde{\bm{U}} = \bm{U} \bm{G}_u^{-1/2}$ & Left shared orthogonal frame from the polar factor. \\
$\widetilde{\bm{V}} = \bm{G}_v^{-1/2} \bm{V}$ & Right shared orthogonal frame from the polar factor. \\
$\bm{\Delta}_m$ & Generic merged tensor update produced by a merging operator on the current tensor. \\
$\bm{\Delta}_{\mathrm{DESA}}$ & DESA merged tensor update reconstructed in the shared spectral frame. \\
$E_i = \|\bm{\delta}_i\|_F^2$ & Full task-vector energy of expert $i$, before spectral truncation. \\
$\mathrm{block}(a)$ & Expert from which pooled atom $a$ originates. \\
$B_i = \{a : \mathrm{block}(a) = i\}$ & Subset of indices originating from expert $i$. \\
$e_i = \sum_{a:\mathrm{block}(a)=i} s_a^2$ & Retained spectral energy supplied by expert $i$ on the current tensor. \\
$\mathrm{ef}_k(i) = e_i / E_i$ & Energy fraction of expert $i$ retained by rank-$k$ truncation. \\
$\alpha_i = e_i / \sum_j e_j$ & Expert $i$'s normalized TSV allocation share on the current tensor. \\
$\beta$ & Equalization exponent controlling how strongly DESA moves away from the supply-determined split. \\
$u_i = e_i^{\,1-\beta}$ & Reference allocation used by DESA before imposing retention floors. \\
$\bm \phi$ & Expert-specific retention-floor vector relative to TSV's normalized allocation. \\
$t_i^\star$ & DESA target expert-level allocation after clamp-and-renormalize. \\
$\bm c_i$ & Expert-attributed contribution to the merged tensor update. \\
$\|\bm c_i\|_F^2$ & Delivered energy attributed to expert $i$ after reconstruction. \\
$\mathrm{share}_i$ & Delivered-budget share of expert $i$, obtained by normalizing $\|\bm c_i\|_F^2$ across experts. \\
$\bm{s}^{\mathrm{alloc}}$ & Atom coefficients after DESA blockwise rescaling and final renormalization. \\
$s_c$ & Global scaling coefficient applied after constructing the merged update. \\
\bottomrule
\end{tabular}
\end{table}

Unless otherwise specified, the quantities in~\Cref{tab:appendix-symbols} are defined at the tensor level. DESA is applied independently to each mergeable tensor, and full-model statistics are obtained by aggregating the corresponding tensor-level quantities. In particular, it is useful to distinguish four levels of accounting throughout the appendix: \textit{(i)} the full expert displacement $E_i$, which measures how far each expert moves from the shared base; \textit{(ii)} the retained spectral energy $e_i$, which measures how much of that displacement enters the shared spectral representation; \textit{(iii)} the target allocation $t_i^\star$, which specifies how DESA redistributes retained budget across experts; and \textit{(iv)} the delivered energy $\|\bm c_i\|_F^2$, which measures how much expert-attributed energy is actually present in the reconstructed merged update.
Here \(e_i\) and \(t_i^\star\) are expert-level scalar energies in allocation space, whereas
\(\bm c_i\) is an attributed update term in parameter space; only its Frobenius energy \(\|\bm c_i\|_F^2\) is
directly comparable to the allocation variables. We use \(\mathrm{share}_i\) for the delivered-budget share
defined from the attributed reconstruction terms, and \(\alpha_i\) for the normalized retained spectral-energy
share under TSV; Appendix~\ref{sec:app-proposition} shows that these two coincide for TSV.

The proofs in Appendices~\labelcref{sec:app-proposition,sec:app-closeform,sec:app-correctness,sec:app-renorm} use this accounting to separate three conceptually distinct choices: the truncation rank $k$, which determines how much spectral content is retained; the allocation parameters $\beta$ and $\bm \phi$, which determine how the retained budget is redistributed across experts; and the final global scaling coefficient $s_c$, which controls the overall merge strength after allocation. 

\subsection{Delivered Energy in TSV and Its Supply-Determined Allocation}
\label{sec:app-proposition}

\Cref{sec:3.2} argues that standard spectral merging does not explicitly choose how much budget each expert should receive; instead, the resulting allocation is inherited from the retained spectral mass of
each expert. We now make this statement precise for TSV~\citep{gargiulo2025task} by showing that the delivered energy
attributed to expert \(i\) is exactly the retained spectral energy of that expert's block in the pooled
decomposition.

\begin{proposition} \label{prop1}
For TSV, let \(\gB_i\) denote the pooled singular directions contributed by expert \(i\), and define the
expert-attributed contribution
\[
\bm c_i = \widetilde{\bm{U}}_{:,\gB_i}\,\mathrm{diag}(\bm{s}_{\gB_i})\,\widetilde{\bm{V}}_{\gB_i,:},
\]
where \(\widetilde{\bm{U}} = \mathrm{Polar}(\bm{U})\) and \(\widetilde{\bm{V}} = \mathrm{Polar}(\bm{V})\) are the shared orthogonal
frames of~\Cref{sec:sharedframe}. Then the delivered energy of expert \(i\) is exactly the retained spectral energy
in its block:
\[
\|\bm c_i\|_F^2 = \sum_{a\in \gB_i} s_a^2.
\]
Consequently,
\[
\mathrm{share}_i
=
\frac{\|\bm c_i\|_F^2}{\sum_{i'} \|\bm c_{i'}\|_F^2}
=
\frac{\sum_{a\in \gB_i} s_a^2}{\sum_a s_a^2}
=
\alpha_i .
\]
\end{proposition}

\begin{proof}
By construction, the columns of \(\widetilde{\bm{U}}_{:,\gB_i}\) are orthonormal and the rows of
\(\widetilde{\bm{V}}_{\gB_i,:}\) are orthonormal. Therefore, left and right multiplication preserve the
Frobenius norm of the diagonal block:
\[
\|\bm c_i\|_F^2
=
\left\|
\widetilde{\bm{U}}_{:,\gB_i}\,\mathrm{diag}(\bm{s}_{\gB_i})\,\widetilde{\bm{V}}_{\gB_i,:}
\right\|_F^2
=
\|\mathrm{diag}(\bm{s}_{\gB_i})\|_F^2
=
\sum_{a\in \gB_i} s_a^2.
\]
Normalizing over experts gives
\[
\mathrm{share}_i
=
\frac{\sum_{a\in \gB_i} s_a^2}{\sum_a s_a^2}.
\]
Since \(\alpha_i\) is defined as
\[
\alpha_i = \frac{e_i}{\sum_j e_j},
\qquad
e_i = \sum_{a\in \gB_i} s_a^2,
\]
we obtain \(\mathrm{share}_i = \alpha_i\).
\end{proof}

This proposition establishes the precise sense in which TSV is supply-determined: its delivered-budget
share is not chosen independently of the retained spectrum, but coincides exactly with each expert's
normalized retained spectral energy in the pooled decomposition. In other words, once the rank
truncation is fixed, TSV inherits its expert-level budget split directly from the spectral supply of the
experts themselves.

\subsection{{Formulation and Closed-Form Solution of the DESA Allocation}}
\label{sec:app-closeform}
\Cref{sec:alloc} defines DESA's expert-level allocation as a constrained projection of the reference
allocation \(\bm u\) onto the feasible set imposed by the retention floor. We now show that this
problem is always feasible and that its optimizer has the closed form used in the main text.

\textbf{Zero-energy blocks.} In principle, \(e_i=\sum_{a\in B_i}s_a^2\) can be zero if an expert contributes no retained singular mass on a tensor. 
This case is rare, but we state it here for formal completeness. 
In that case, DESA treats the corresponding block as inactive and excludes it from the allocation step. For notational simplicity, the derivations below are written over the active set only.

\revised{
\begin{lemma}[Entropy-regularized derivation of reference allocation] \label{lemma}
Let $\Delta_N = \{q \in \mathbb{R}^N_{\ge 0} : \sum_i q_i = 1\}$ denote the probability simplex of candidate expert-level allocation distributions, and let $\alpha_i = e_i / \sum_j e_j$ be expert $i$'s retained spectral share ratio from~\Cref{eq:paid}. For any equalization exponent $\beta \ge 0$, consider the entropy-regularized allocation problem:
\[
    q^* = \arg\max_{q \in \Delta_N} \Big\{ H(q) + (1-\beta) \sum_i q_i \log \alpha_i \Big\}, \qquad H(q) = -\sum_i q_i \log q_i.
\]
Then the unique maximizer $q^*$ is given by the normalized reference allocation $q^*_i = u_i / M$, where $u_i = e_i^{1-\beta}$ and $M = \sum_i u_i$ as defined in~\Cref{eq:ref}. 
\end{lemma}
}

\revised{
\begin{proof}
The objective is strictly concave on $\Delta_N$ because the Shannon entropy $H(q)$ has a strictly negative second derivative ($-1/q_i < 0$) and the second term is linear in $q$. Consequently, the maximizer $q^*$ is unique for any given $\beta$. \\
Introducing the Lagrangian 
\[
\mathcal{L}(q, \nu) = H(q) + (1-\beta)\sum_i q_i \log \alpha_i - \nu(\sum_i q_i - 1),
\] the stationarity condition with respect to $q_i$ yields:
\[
    \frac{\partial \mathcal{L}}{\partial q_i} = -\log q_i - 1 + (1-\beta)\log \alpha_i - \nu = 0 \quad \Longrightarrow \quad q^*_i = \alpha_i^{1-\beta}\,e^{-1-\nu}.
\]
Since $e^{-1-\nu}$ is a constant independent of $i$ and $\alpha_i \propto e_i$, we have $q^*_i \propto \alpha_i^{1-\beta} \propto e_i^{1-\beta}$. Setting $u_i = e_i^{1-\beta}$ and normalizing by $M = \sum_i u_i$ directly yields $q^*_i = u_i / M$.
\end{proof}
\Cref{lemma} gives~\Cref{eq:ref} a clear variational interpretation: $H(q)$ regularizes the allocation toward uniformity to prevent over-concentration, while $\sum_i q_i \log \alpha_i$ rewards alignment with the spectral supply, with $\beta$ balancing their trade-off. 
Moreover, $M := \sum_i u_i$ represents the total mass (normalizing sum) of the unnormalized reference allocation $u$; it is introduced solely for notational conciseness, and nothing in the final merged update depends on its specific value.
}

Recall that DESA defines
\[
u_i = e_i^{\,1-\beta},
\qquad
M = \sum_i u_i,
\]
and solves
\[
\bm t^\star
=
\arg\min_{\bm t\in \mathcal C} D(\bm t\|\bm u),
\qquad
\mathcal C
=
\left\{
\bm t\in\mathbb{R}^N_{>0}:
\sum_i t_i = M,\;
t_i \ge \phi_i \alpha_i M
\right\},
\]
where
\[
D(\bm t\|\bm u)
=
\sum_i
\left(
t_i \log \frac{t_i}{u_i} - t_i + u_i
\right).
\]

For convenience, define the lower bound
\[
\ell_i := \phi_i \alpha_i M.
\]

\paragraph{Feasibility.}
The feasible set \(\mathcal C\) is always nonempty. Since \(\sum_i \alpha_i = 1\) and \(\phi_i\in[0,1)\),
the total mass required by the floors is
\[
\sum_i \ell_i
=
\sum_i \phi_i \alpha_i M
<
 M \sum_i \alpha_i
=
M.
\]
Hence the lower bounds consume strictly less than the total mass \(M\), so there always remains
positive mass to distribute over the experts.

\begin{proposition} \label{prop:desa-closed-form}
The optimization problem above has a unique solution, and it is given by
\[
t_i^\star = \max(\ell_i,\lambda u_i),
\qquad
\ell_i = \phi_i \alpha_i M,
\]
where \(\lambda>0\) is the unique scalar such that
\[
\sum_i t_i^\star = M.
\]
\end{proposition}

\begin{proof}
The objective
\[
D(\bm t\|\bm u)
=
\sum_i
\left(
t_i \log \frac{t_i}{u_i} - t_i + u_i
\right)
\]
is strictly convex on \(\mathbb{R}^N_{>0}\), since each coordinate function
\[
t_i \mapsto t_i \log \frac{t_i}{u_i} - t_i + u_i
\]
has second derivative \(1/t_i > 0\). Because \(\mathcal C\) is convex and nonempty, the minimizer
is unique.

Introduce the lower bounds explicitly and write the problem as
\[
\min_{\bm t\in\mathbb{R}^N_{>0}}
\sum_i
\left(
t_i \log \frac{t_i}{u_i} - t_i + u_i
\right)
\quad
\text{subject to}
\quad
\sum_i t_i = M,\qquad t_i \ge \ell_i\ \forall i.
\]
Its Lagrangian is
\[
\mathcal L(\bm t,\nu,\bm\mu)
=
\sum_i
\left(
t_i \log \frac{t_i}{u_i} - t_i + u_i
\right)
+
\nu\left(\sum_i t_i - M\right)
+
\sum_i \mu_i(\ell_i - t_i),
\]
with multipliers \(\mu_i \ge 0\). The stationarity condition is
\[
\frac{\partial \mathcal L}{\partial t_i}
=
\log\frac{t_i}{u_i} + \nu - \mu_i
=
0.
\]

If the lower bound is inactive, i.e. \(t_i > \ell_i\), complementary slackness gives \(\mu_i=0\), so
\[
t_i = u_i e^{-\nu}.
\]
Writing \(\lambda = e^{-\nu} > 0\), every inactive coordinate satisfies
\[
t_i = \lambda u_i.
\]
If the lower bound is active, then \(t_i = \ell_i\). Therefore every optimal coordinate must have the form
\[
t_i^\star = \max(\ell_i,\lambda u_i).
\]

It remains to determine \(\lambda\). Define
\[
F(\lambda) = \sum_i \max(\ell_i,\lambda u_i).
\]
Each term is continuous and nondecreasing in \(\lambda\), so \(F\) is continuous and nondecreasing.
Moreover,
\[
F(0) = \sum_i \ell_i < M,
\]
while \(F(\lambda)\to\infty\) as \(\lambda\to\infty\). Hence there exists \(\lambda>0\) such that
\(F(\lambda)=M\). By strict convexity of the original problem, the optimizer is unique, and so is
this value of \(\lambda\). Therefore
\[
t_i^\star = \max(\ell_i,\lambda u_i)
\]
is the unique solution.
\end{proof}

This proposition makes the role of DESA's two allocation controls explicit. The exponent \(\beta\)
determines the reference split \(u_i=e_i^{\,1-\beta}\), while the floor imposes the lower
bound \(\ell_i=\phi_i\alpha_i M\). Experts whose reference allocation falls below their floor are clamped
to the floor, and the remaining mass is distributed proportionally to \(\bm u\) over the unconstrained
experts. 
In particular, DESA recovers TSV as a special case: when \(\beta=0\) and \(\bm\phi=\bm0\), we have
\(\bm u=\bm{e}\) and therefore \(\bm t^\star=\bm{e}\).

\subsection{Correctness of the Clamp-and-Renormalize Projection}
\label{sec:app-correctness}
\begin{algorithm}[t]
\caption{CLAMPRENORM: projection under retention floor}
\label{alg:clamp-renorm}
\begin{algorithmic}[1]
\Require Utilities $\bm{u} \in \mathbb{R}_{> 0}^N$, floor fractions $\mathrm{floorfrac} \in [0,1)^N$ with $\sum_i \mathrm{floorfrac}_i < 1$
\Ensure Target budgets $\bm{t} \in \mathbb{R}_{\ge 0}^N$ such that $t_i \ge \mathrm{floorfrac}_i M$ for all $i$, $\sum_i t_i = M$ where $M=\sum_i u_i$, and the remaining mass is distributed proportionally to $\bm{u}$ over unconstrained experts
\State $M \leftarrow \sum_i u_i$
\State $\bm{t} \leftarrow \bm{u}$
\State $\mathcal{A} \leftarrow \{1, \ldots, N\}$ \Comment{active experts}
\While{true}
    \State $\mathcal{V} \leftarrow \{\, i \in \mathcal{A} : t_i < \mathrm{floorfrac}_i M \,\}$
    \If{$\mathcal{V} = \emptyset$}
        \State \textbf{break}
    \EndIf
    \For{each $i \in \mathcal{V}$}
        \State $t_i \leftarrow \mathrm{floorfrac}_i M$
    \EndFor
    \State $\mathcal{A} \leftarrow \mathcal{A} \setminus \mathcal{V}$
    \State $R \leftarrow M - \sum_{i \notin \mathcal{A}} t_i$ \Comment{remaining mass}
    \If{$\mathcal{A} = \emptyset$}
        \State \textbf{break}
    \EndIf
    \State $Z \leftarrow \sum_{i \in \mathcal{A}} u_i$
    \For{each $i \in \mathcal{A}$}
        \State $t_i \leftarrow R \cdot u_i / Z$
    \EndFor
\EndWhile
\State \Return $\bm{t}$
\end{algorithmic}
\end{algorithm}

\Cref{sec:alloc} implements the DESA allocation through the \textsc{ClampRenorm} procedure in
\Cref{alg:clamp-renorm}. We now show that this procedure returns exactly the optimizer characterized in
Appendix~\ref{sec:app-closeform}, rather than a heuristic approximation.

Recall that \Cref{alg:clamp-renorm} takes as input the reference utilities \(\bm u\in\mathbb{R}^N_{> 0}\) and the floor
fractions \(\mathrm{floorfrac}\in[0,1)^N\), where
\[
\mathrm{floorfrac}_i = \phi_i \alpha_i,
\qquad
M = \sum_i u_i,
\]
and returns a target allocation \(\bm t\in\mathbb{R}^N_{\ge 0}\) such that
\[
\sum_i t_i = M,
\qquad
t_i \ge \mathrm{floorfrac}_i M \quad \forall i.
\]
Writing
\[
\ell_i := \mathrm{floorfrac}_i M = \phi_i \alpha_i M,
\]
the optimizer derived in Appendix~\ref{sec:app-closeform} has the form
\[
t_i^\star = \max(\ell_i,\lambda u_i)
\]
for the unique \(\lambda>0\) satisfying \(\sum_i t_i^\star = M\).

\begin{proposition}
\label{prop:clamp-renorm-correct}
 \textsc{ClampRenorm}~(\Cref{alg:clamp-renorm}) terminates in at most \(N\) iterations and returns the allocation
\[
t_i = \max(\ell_i,\lambda u_i),
\qquad
\ell_i = \phi_i \alpha_i M,
\]
where \(\lambda>0\) is chosen so that \(\sum_i t_i = M\). Consequently, it returns the unique optimizer \(\bm t^\star\) of \Cref{eq:desa-program}.
\end{proposition}

\begin{proof}
Let \(\mathcal{A}\) denote the active set maintained by \Cref{alg:clamp-renorm}, i.e., the experts that have not yet been
clamped to their lower bounds. At initialization, \(\mathcal{A}=\{1,\dots,N\}\) and \(\bm t=\bm u\).

At each iteration, the algorithm identifies the set
\[
\mathcal{V} = \{\, i\in \mathcal{A} : t_i < \ell_i \,\}
\]
of currently active experts whose proportional allocation would violate their lower bound. Every such
coordinate is clamped to
\[
t_i = \ell_i,
\qquad i\in \mathcal{V},
\]
and then removed from the active set. The remaining mass is
\[
R = M - \sum_{i\notin \mathcal{A}} t_i,
\]
and this mass is redistributed over the updated active set in proportion to \(\bm u\), namely
\[
t_i = R\,\frac{u_i}{\sum_{j\in \mathcal{A}} u_j},
\qquad i\in \mathcal{A}.
\]
Thus, after every redistribution step, all unclamped coordinates satisfy
\[
t_i = \lambda u_i
\qquad\text{for all } i\in \mathcal{A},
\]
for one common scalar
\[
\lambda = \frac{R}{\sum_{j\in \mathcal{A}} u_j},
\]
while all coordinates outside \(\mathcal{A}\) satisfy
\[
t_i = \ell_i.
\]

Therefore, throughout the procedure, the iterate \(\bm t\) always has the structure
\[
t_i =
\begin{cases}
\ell_i, & i\notin \mathcal{A},\\[4pt]
\lambda u_i, & i\in \mathcal{A},
\end{cases}
\]
for some active set \(\mathcal{A}\) and scalar \(\lambda>0\). If some active coordinate still violates its lower
bound, it is added to \(\mathcal{V}\) and clamped in the next pass. Since at least one index is removed from
\(\mathcal{A}\) whenever \(\mathcal{V}\neq\varnothing\), the active set can only shrink, and the algorithm terminates in at
most \(N\) iterations.

At termination, there is no active coordinate with \(t_i<\ell_i\). Hence the returned vector satisfies
\[
t_i \ge \ell_i \quad \forall i,
\qquad
\sum_i t_i = M,
\]
and has the form
\[
t_i = \max(\ell_i,\lambda u_i)
\]
for some \(\lambda>0\). By~\Cref{prop:desa-closed-form}, this is exactly the unique optimizer of~\Cref{eq:desa-program}. Therefore
\Cref{alg:clamp-renorm} returns \(\bm t^\star\).
\end{proof}

The proposition shows that \textsc{ClampRenorm} is not an approximation to the DESA allocation
problem: it computes the exact generalized-KL projection onto the simplex with retention floors.
Operationally, the procedure repeatedly clamps experts whose reference allocation falls below
their floor and redistributes the remaining mass proportionally to the reference utilities over the
unconstrained experts.

\subsection{Energy Preservation and the Role of Final Renormalization}
\label{sec:app-renorm}

\revised{Once the target allocation $t^\star$ is obtained, its realization on the retained singular values $s_a$ follows directly from two steps:
\begin{enumerate}
    \item \textbf{Block-wise uniform scaling:} DESA reallocates budget \emph{across} experts without distorting the relative importance of singular directions \emph{within} each expert. Therefore, all atoms $a \in B_i$ belonging to expert $i$ must be scaled by a single common factor $\rho_i > 0$, i.e., $s^{\mathrm{alloc}}_a = \rho_i s_a$.
    \item \textbf{Matching the target energy:} In the shared orthogonal frame, the spectral energy is quadratic in the singular values. Setting the rescaled block energy of expert $i$ equal to its target allocation $t^\star_i$ gives:
    \[
    \sum_{a \in B_i} \left(s^{\mathrm{alloc}}_a\right)^2 = \sum_{a \in B_i} (\rho_i s_a)^2 = \rho_i^2 \sum_{a \in B_i} s_a^2 = \rho_i^2 e_i = t^\star_i.
    \]
    Solving for $\rho_i$ uniquely yields $\rho_i = \sqrt{t^\star_i / e_i}$, which gives
    \[
    s^{\mathrm{alloc}}_a = \sqrt{\frac{t^\star_{\mathrm{block}(a)}}{e_{\mathrm{block}(a)}}} \, s_a,
    \]
\end{enumerate}
followed by the final global renormalization
\[
s^{\mathrm{alloc}} \leftarrow \gamma s^{\mathrm{alloc}}, \qquad \gamma := \frac{\|s\|_2}{\|s^{\mathrm{alloc}}\|_2}.
\]
The following proposition formalizes the role of this final step.}

\begin{proposition}
\label{prop:final-renorm}
Let \(\bm{s}^{\mathrm{alloc}}\) denote the atom coefficients after blockwise rescaling and before the final
global renormalization. Then:

\begin{enumerate}
    \item for each expert \(i\), the pre-renormalization block energy equals the DESA target,
    \[
    \sum_{a\in \gB_i} (s_a^{\mathrm{alloc}})^2 = t_i^\star;
    \]
    \item after the renormalization \(\bm{s}^{\mathrm{alloc}}\leftarrow \gamma \bm{s}^{\mathrm{alloc}}\), the block energies remain
    proportional to \(\bm t^\star\), i.e.
    \[
    \sum_{a\in \gB_i} (\gamma s_a^{\mathrm{alloc}})^2 = \gamma^2 t_i^\star;
    \]
    \item the total retained spectral norm is restored,
    \[
    \|\gamma \bm{s}^{\mathrm{alloc}}\|_2 = \|\bm{s}\|_2;
    \]
    \item the reconstructed merged update satisfies
    \[
    \|\bm{\Delta}_{\mathrm{DESA}}\|_F = \|\bm{s}\|_2.
    \]
\end{enumerate}
\end{proposition}

\begin{proof}
For any expert \(i\), the blockwise rescaling factor depends only on the expert block, so
\[
\sum_{a\in \gB_i} (s_a^{\mathrm{alloc}})^2
=
\sum_{a\in \gB_i}
\frac{t_i^\star}{e_i}s_a^2
=
\frac{t_i^\star}{e_i}\sum_{a\in \gB_i}s_a^2
=
t_i^\star,
\]
since \(e_i=\sum_{a\in \gB_i}s_a^2\). This proves the first claim.

After the final renormalization, every atom coefficient is multiplied by the same scalar \(\gamma\), so
\[
\sum_{a\in \gB_i} (\gamma s_a^{\mathrm{alloc}})^2
=
\gamma^2 \sum_{a\in \gB_i} (s_a^{\mathrm{alloc}})^2
=
\gamma^2 t_i^\star,
\]
which proves the second claim. In particular, for any \(i,j\),
\[
\frac{\sum_{a\in \gB_i} (\gamma s_a^{\mathrm{alloc}})^2}
     {\sum_{b\in \gB_j} (\gamma s_b^{\mathrm{alloc}})^2}
=
\frac{t_i^\star}{t_j^\star},
\]
so the renormalization preserves the relative allocation across experts.

The third claim holds by construction of
\[
\gamma = \frac{\|\bm{s}\|_2}{\|\bm{s}^{\mathrm{alloc}}\|_2}.
\]
Finally, since \(\widetilde{\bm{U}}^\top \widetilde{\bm{U}} = \bm{I}\) and \(\widetilde{\bm{V}} \widetilde{\bm{V}}^\top = \bm{I}\), left and right
multiplication by the shared orthogonal frames preserves the Frobenius norm, and therefore
\[
\|\bm{\Delta}_{\mathrm{DESA}}\|_F
=
\left\|
\widetilde{\bm{U}}\,\mathrm{diag}(\gamma \bm{s}^{\mathrm{alloc}})\,\widetilde{\bm{V}}
\right\|_F
=
\|\mathrm{diag}(\gamma \bm{s}^{\mathrm{alloc}})\|_F
=
\|\gamma \bm{s}^{\mathrm{alloc}}\|_2
=
\|\bm{s}\|_2.
\]
This proves the fourth claim.
\end{proof}

Therefore, the final renormalization does not alter DESA's expert-level allocation pattern; it only
restores the total retained spectral norm after reallocation. This is why the allocation parameters
\(\beta\) and \(\bm \phi\) control relative budget across experts, while the scalar \(s_c\) remains the sole
parameter controlling the overall merge strength. As shown empirically in~\Cref{tab:abl-final-norm}, omitting this step
can cause severe inflation of the merged-update norm and destabilize performance.

%% file: sec/x_appendix_B.tex
\section{Additional Experimental Details}
\label{sec:app-experimental-details}

\subsection{Expert Pools and Training Details}
\label{sec:app-expert-training}

Both expert pools are RLVR-trained from a single shared initialization $\bm{\theta}_0$, so
that every task vector $\bm{\delta}_i=\bm{\theta}_i-\bm{\theta}_0$ is measured against the same base
(\Cref{sec:analysis}).

\paragraph{Language pool.}
The language pool starts from Qwen2.5-7B-Instruct~\citep{qwen25technicalreport} and
comprises five experts, one per domain. Four of them are the public RLVR checkpoints
released by their source works; we train the mathematics
expert ourselves, since no matching checkpoint from the same base was available.
\Cref{tab:app-lang-experts} lists the provenance of each expert. For the released
checkpoints, we refer the reader to the corresponding papers for full training recipes.
Below, we detail only the mathematics expert we train.

\begin{table}[h]
\centering
\caption{Language expert pool. All experts share the Qwen2.5-7B-Instruct base. Four are
released RLVR checkpoints used as-is; the mathematics expert is trained by us.}
\label{tab:app-lang-experts}
\small
\begin{tabular}{@{}llll@{}}
\toprule
\textbf{Domain} & \textbf{Checkpoint} & \textbf{RL objective} & \textbf{Provenance} \\
\midrule
Tool use          & ToolRL-grpo-cold        & GRPO, rule-based reward & released \citep{qian2025toolrl} \\
Tabular reasoning & Table-R1-Zero-7B        & GRPO, rule-based reward & released \citep{yang2025table} \\
Embodied control  & GiGPO-ALFWorld          & GiGPO, task reward      & released \citep{feng2025group} \\
Medical           & AlphaMed-7B-instruct-rl & GRPO, rule-based reward & released \citep{liu2025beyond} \\
Mathematics       & (this work)             & GRPO on DAPO-Math-17k   & trained by us \\
\bottomrule
\end{tabular}
\end{table}

\paragraph{Mathematics expert (trained by us).}
We train the mathematics expert with GRPO~\citep{shao2024deepseekmath} on
DAPO-Math-17k~\citep{yu2025dapo}. The reward is a rule-based verifier that checks the boxed final answer,
with a small format term (weight $0.1$) and an overlong-response soft penalty (buffer
$4096$ tokens, penalty factor $1.0$). We disable the KL penalty, apply DAPO Clip-Higher
($\varepsilon_{\text{low}}=0.2$, $\varepsilon_{\text{high}}=0.28$), token-mean loss
aggregation, and online dynamic sampling that keeps only prompts whose batch accuracy
lies in $(0.01, 0.99)$. Optimization uses AdamW in bf16 with learning rate $1\!\times\!10^{-6}$,
weight decay $0.1$, and $10$ warmup steps; both the parameters and the released weights
are kept in bf16. Each step samples $16$ responses per prompt at temperature $1.0$ and
top-$p$ $1.0$, with maximum prompt length $2048$ and maximum response length $20480$.
The batch geometry follows DAPO's $512$ prompts $\times\,16$ responses on $64$ GPUs and is
scaled down only by the available GPU count, holding the per-device global batch and the
minibatch-to-rollout ratio fixed.

\paragraph{Vision-language pool.}
The vision-language pool starts from OneThinker-SFT (a Qwen3-VL 8B SFT
model)~\citep{feng2026onethinker} and comprises four experts, all trained by us with
GRPO~\citep{shao2024deepseekmath}: spatial reasoning, video object localization,
temporal grounding, and multimodal mathematics. All four share the same optimizer and
rollout settings: AdamW in bf16, learning rate $2\!\times\!10^{-6}$, rollout batch and
global batch of $256$, tensor-parallel size $1$, and the same $(0.01, 0.99)$
dynamic-sampling filter and differ only in their rule-based reward and training data
(bounding-box, temporal-interval, or answer-matching signals for the localization,
grounding, and reasoning axes respectively). The grounding and mathematics experts are
trained for three epochs.
The training configuration of joint GRPO is the same as each expert.

\paragraph{Checkpoint selection.}
We do not perform in-training validation; checkpoints are
saved at a fixed cadence, and the released expert is taken at a fixed training step rather
than by best-dev selection.

\subsection{Evaluation Benchmarks and Metrics}
\label{sec:app-eval-metrics}

\paragraph{Benchmarks per domain.}
In the language setting we evaluate tabular reasoning on WTQ~\citep{pasupat2015compositional}, HiTab~\citep{cheng2022hitab}, TabMWP~\citep{lu2022dynamic}, TabMCQ~\citep{jauhar2016tabmcq}, FeTaQA~\citep{nan2022fetaqa}, TabFact~\citep{chen2019tabfact} and
PubHealthTab~\citep{akhtar2022pubhealthtab}; {mathematics} on AIME, AMC, MATH-500~\citep{lightman2023lets} and OlympiadBench~\citep{he2024olympiadbench}; {tool use} on BFCL v3~\citep{patil2025bfcl};
{embodied} on ALFWorld~\citep{shridhar2020alfworld}; and {medical} on MMLU-Pro-Health~\citep{wang2024mmlu}, MedMCQA~\citep{pal2022medmcqa}, MedQA~\citep{jin2020disease}, and PubMedQA~\citep{jin2019pubmedqa}.
In the vision-language setting we evaluate spatial reasoning on Maze~\citep{ivanitskiy2023configurable}, SPAR-Bench~\citep{zhang2025flatland} and MMSI-Bench~\citep{yang2026mmsi};
{VidObjLoc} on STVG~\citep{li2025llava} and GOT-10k~\citep{huang2019got}; {Temporal Grounding} on ActivityNet~\citep{krishna2017dense}, Charades~\citep{gao2017tall}, and ANet-RTL~\citep{huang2024lita}; and
{multimodal math} on Geometry3K~\citep{lu2021inter}.
Every benchmark is run under one protocol shared by the base model, the experts and all merges.
\Cref{tab:app-benchmarks} lists the benchmarks that constitute each domain in both pools.

\begin{table}[h]
\centering
\caption{Benchmarks composing each evaluation domain. Language experts share the
Qwen2.5-7B-Instruct base; vision-language experts share the OneThinker-SFT base.}
\label{tab:app-benchmarks}
\small
\begin{tabular}{@{}lll@{}}
\toprule
\textbf{Pool} & \textbf{Domains} & \textbf{Benchmarks} \\
\midrule
\multirow{5}{*}{Language}
 & Tabular reasoning & WTQ, HiTab, TabMWP, TabMCQ, FeTaQA, TabFact, PubHealthTab \\
 & Mathematics       & AIME, AMC, MATH-500, OlympiadBench \\
 & Tool use          & BFCL v3 \\
 & Embodied control  & ALFWorld \\
 & Medical           & MMLU-Pro-Health, MedMCQA, MedQA, PubMedQA \\
\midrule
\multirow{4}{*}{\shortstack[l]{Vision-\\language}}
 & Spatial reasoning         & Maze, SPAR-Bench, MMSI-Bench \\
 & Video object localization & STVG, GOT-10k \\
 & Temporal grounding        & ActivityNet, Charades, ANet-RTL \\
 & Multimodal mathematics    & Geometry3K \\
\bottomrule
\end{tabular}
\end{table}

\paragraph{Accuracy and Aggregation.}
Each benchmark is scored by task-specific rule-based correctness (boxed-answer matching
for mathematics, label or exact-answer matching for the QA suites, and the benchmark's
own verifier for tool use, embodied control, and localization/grounding), reported as a
percentage. A domain score is the macro-average of its constituent
benchmarks, and the overall score is the unweighted mean over axes:
for the five language axes and the analogous macro over the four vision-language axes. We
use macro-averaging throughout so that a domain with many benchmarks does not dominate the
aggregate.

\paragraph{Recovery.}
For a domain $i$ with shared base score $S^{\mathrm{base}}_i$, single-expert score
$S^{\mathrm{expert}}_i$, and merged-model score $S^{\mathrm{merged}}_i$, recovery is the
per-domain fraction of the expert's gain over the base that the merged model retains:
\begin{equation}
\mathrm{recovery}_i
=
\frac{S^{\mathrm{merged}}_i - S^{\mathrm{base}}_i}
     {S^{\mathrm{expert}}_i - S^{\mathrm{base}}_i}\times 100\%,
\label{eq:app-recovery}
\end{equation}
where the expert is the domain's own single expert and the base is the shared
initialization $\bm{\theta}_0$. A value of $100\%$ means the merged model matches the
standalone expert on that domain. Values above $100\%$ occur when the merged model exceeds
the standalone expert (its gain over the base is larger than the expert's own), and
values below $0\%$ when merging moves the domain below the base. Because the denominator is
the expert's own gain, the ratio is most informative on axes where that gain is
substantial and is correspondingly sensitive on axes whose expert barely moves the base.

\subsection{Measuring bf16 Apparent Sparsity}
\label{sec:app-bf16-sparsity}

For expert $i$ and each weight tensor $\mW$, we compute the task vector in the operational precision used during model merging: checkpoints stored in \texttt{bf16} are cast to and subtracted in \texttt{float64}, i.e., $\bm{\delta}_{i, \mW} = \mW_i - \mW_0$. An entry is strictly counted as zero only if it vanishes identically after subtraction, with no numerical threshold applied. The aggregate zero fraction $z_i$ of expert $i$ over a tensor collection $\mathcal{T}$ is given by:
\begin{equation}
  z_i = \frac{\sum_{\mW\in\mathcal{T}} \#\{\,j : [\bm{\delta}_{i,\mW}]_j = 0\,\}}
             {\sum_{\mW\in\mathcal{T}} \operatorname{numel}(\mW)},
\end{equation}
where $\mathcal{T}$ denotes the set of all weight tensors across all layers of the model.

\subsection{Merging Implementation Details}

All methods are applied in the shared-base setting of~\Cref{sec:analysis}: each expert checkpoint is converted
to a task vector \(\bm{\delta}_i=\bm{\theta}_i-\bm{\theta}_0\), and the merged model is obtained by adding the merged
update back to the same base model \(\bm{\theta}_0\). We perform full-parameter merging, i.e., all parameter
tensors with matching name and shape across the base model and all expert checkpoints are included.

For spectral methods, each parameter tensor is processed independently in matrix form. Following TSV~\citep{gargiulo2025task}, for a tensor of shape \(\mathrm{rows}\times\mathrm{cols}\), we retain
$
k=\left\lfloor \frac{\min(\mathrm{rows},\mathrm{cols})}{N}\right\rfloor
$
singular triplets per expert, where \(N\) is the number of experts being merged. DESA and TSV
therefore use the same tensor set and the same rank budget; they differ only in how the retained
spectral energy is allocated across experts after the shared spectral frame is formed.

All compared methods are run through MergeKit~\citep{mergekit} under the same shared-base and
full-parameter setting.
\revised{Following standard practice in the model-merging literature~\citep{yadav2023ties, gargiulo2025task}, we select all hyperparameters based on macro-average performance on a small held-out validation set.}

\paragraph{Systematic Floor Selection via Anchor Inversion.}
Rather than performing a costly combinatorial grid search over the retention floors $(\phi_1, \dots, \phi_N)$, DESA derives $\phi_i$ analytically from a lightweight one-dimensional sweep over the equalization exponent $\beta$ (with all floors initially disabled, $\phi_i = 0$). Specifically, let $q_i \propto e_i^{1-\beta}$ denote the normalized reference share and $p_i = t^\star_i / M = \max(\phi_i \alpha_i, \lambda q_i)$ denote the target allocated share satisfying $\sum_i p_i = 1$. If a mild equalization run (e.g., $\beta \in \{0.25, 0.5\}$) reveals that a dominant donor expert $i$ maintains strong validation performance at a reduced delivered share $b_i < \alpha_i$ before degrading at larger $\beta$, we can directly lock in this safe operating point as a retention constraint under stronger equalization by inverting the anchor ratio:
\begin{equation}
    \phi_i = \frac{b_i}{\alpha_i},
\end{equation}
which guarantees $p_i \ge b_i$ for any subsequent $\beta$. Experts that are net beneficiaries of equalization or insensitive to mild budget drawdown naturally retain $\phi_i = 0$. This ``observe-and-clamp'' workflow reduces floor selection to a direct analytical readout from the 1D $\beta$-sweep. Moreover, because the truncated SVDs and polar factors ($\tilde{U}, \tilde{V}$) are computed and cached only once per tensor, evaluating a new $(\beta, \phi)$ allocation requires only scalar rescaling and matrix multiplication, taking less than $1$ second to construct the merged checkpoint.

\paragraph{Hyperparameter Settings.}
Following the anchor-inversion workflow described above, we adopt a minimal setup by applying a non-zero retention floor to \textbf{only the single most vulnerable donor expert}. Specifically, for the language expert pool, our unconstrained (floor-free) 1D $\beta$-sweep shows that a mild setting of $\beta = 0.25$ yields an embodied retention ratio ($b_{\text{emb}} / \alpha_{\text{emb}}$) of $0.88$ while preserving a strong accuracy of $94.50\%$, whereas larger values of $\beta$ over-deplete this dominant donor (Figure~\ref{fig:beta_floor}b). We therefore fix $\phi_{\text{emb}} = 0.88$ (leaving $\phi_i = 0$ for Table, Math, Tool, and Medical) and set $\beta = 1.5$ and $s_c = 1.25$. Notably, we did not conduct extensive multi-expert floor tuning across either pool; jointly optimizing retention floors for multiple donor experts represents a promising avenue that could yield further performance gains.

\subsection{Baseline Details}
\label{sec:app-baselines}

We describe each merging baseline and the implementation we use for all comparisons.

\paragraph{TSV~\citep{gargiulo2025task}.}
Task Singular Vectors is our closest spectral predecessor. For each $2$D weight of
shape $m\times n$ ($r=\min(m,n)$) it takes every expert's top-$k=\lfloor r/N\rfloor$
singular triplets, stacks them into pooled factors $\bm U,\bm s,\bm V$, and reconstructs
$\bm\Delta=\operatorname{Polar}(\bm U)\,\operatorname{diag}(\bm s)\,\operatorname{Polar}(\bm V)$,
where the polar factors whiten the non-orthogonal pooled frames. Setting $k=\lfloor r/N\rfloor$ lets the $N$ experts jointly fill the
retained subspace without exceeding full rank, so $k$ is fixed per tensor rather than
tuned. Its limitation, which motivates DESA, is that retained singular values are
used unchanged, fixing each expert's delivered budget to its own supply-determined
spectral energy.

\paragraph{Iso-C~\citep{marczak2025no}.}
Isotropic merging in the common subspace first sums the experts' task vectors into
$\bm\Delta_{\mathrm{TA}}$, takes its SVD $\bm U\bm\Sigma \bm V^\top$, replaces the entire spectrum
with its mean $\bar\sigma=\tfrac1r\sum_i\sigma_i$, and reconstructs
$\bm\Delta=\bar\sigma\,\bm U\bm V^\top$. Flattening every singular value to the same $\bar\sigma$ makes the merged
update isotropic in the common subspace, equalising directions rather than experts.
The algorithm contains no per-expert coefficient anywhere, so it cannot target how
much budget an individual expert delivers, the axis DESA acts on, even though it
is among the stronger spectral baselines.

\paragraph{ISO-Merger~\citep{zhu2026iso}.}
ISO-Merger inherits the base spectrum and optimises only the singular frames. For each
$2$D weight it keeps the base singular values $\bm S_0$ fixed, sign-aligns every expert's
$\bm U_i,\bm V_i$ to the base, projects the frame displacements onto the Stiefel tangent
spaces, masks the trailing modes, solves a ridge-regularised
unit-retention system for per-expert coefficients (clipped to $[0,1.5]$), aggregates
them, and retracts via polar factors to form $\bm W^\star=\bm U^\star \bm S_0 \bm V^{\star\top}$; $1$D
parameters are averaged. By construction the merged model reuses the base spectrum, so
it edits directions but not spectral magnitudes and therefore cannot reallocate
delivered spectral energy across experts the way DESA does.

\paragraph{Task Arithmetic~\citep{ilharco2022editing}.}
Task Arithmetic adds the unweighted sum of task vectors back to the base,
$\bm{\theta}_0+\lambda\sum_i\bm{\delta}_i$. In mergekit it is the generalized task-arithmetic
operator with no sign consensus and no sparsification, so every coordinate of every
expert is kept at full magnitude. This makes it the simplest data-free, training-free
merge and the reference point against which interference-reduction methods are
measured. Because RLVR task vectors are nearly orthogonal and heterogeneous in norm,
the raw sum lets the largest-norm experts dominate, which manifests as the strongly
negative tool-use recovery we observe.

\paragraph{TIES~\citep{yadav2023ties}.}
TIES reduces interference in three coordinate-level steps: trim each task vector to its
top-magnitude entries, elect a per-coordinate majority sign from the sum of signed
values, and average only the entries agreeing with the elected sign, normalising by the
count of agreeing experts. In mergekit it is the generalized operator with
\texttt{magnitude} sparsification and \texttt{sum} consensus. The design assumes useful
signal lives in large-magnitude, sign-consistent coordinates. Under RLVR task
vectors---where most coordinates quantise to zero in bf16 and pairwise sign agreement
sits near chance---both the magnitude ranking and the sign vote become weak signals.

\paragraph{DARE~\citep{DARE}.}
DARE drops task-vector entries with probability $1-d$ via a Bernoulli
mask and rescales survivors by $1/d$ so the update's expectation is preserved, then sums
them onto the base with no sign consensus (\texttt{random} sparsification, rescale on).
The stochastic pruning is meant to thin dense supervised updates while keeping their
expected direction. On RLVR experts the update is already apparently sparse, so random
dropping mostly discards genuine signal, and the $1/d$ rescaling amplifies the surviving
heterogeneity---driving the large negative tool-use recovery we report.

\paragraph{DARE-TIES~\citep{DARE}.}
DARE-TIES combines DARE's stochastic drop-and-rescale with TIES's sign election: each
task vector is randomly pruned and rescaled by $1/d$, then a majority sign is computed
from the summed values and only sign-agreeing survivors are merged (\texttt{random}
sparsification, \texttt{sum} consensus, rescale on). It aims to pair DARE's update
thinning with TIES's conflict resolution. Because RLVR task vectors are near-orthogonal
with chance-level sign agreement, the consensus step arbitrates essentially random signs
on top of already-sparse updates, giving one of the weakest recoveries among the
coordinate methods on the language pool.

\paragraph{Breadcrumbs~\citep{davari2024model}.}
Model Breadcrumbs keeps a middle band of each task vector: it removes both the
largest-magnitude outliers and the smallest entries, retaining a
\texttt{density} fraction in between, then sums the masked deltas onto the base
(\texttt{magnitude\_outliers} sparsification). Discarding outliers is meant to suppress
noisy, disruptive weights while keeping the bulk of the useful update. As with the other
magnitude-based masks, this presumes a reliable magnitude ordering; under bf16-quantised
RLVR deltas most coordinates are exactly tied at zero, so the retained band is a weak
proxy for task-relevant signal.

\paragraph{DELLA~\citep{deep2024della}.}
DELLA replaces hard thresholding with rank-based stochastic pruning: within each row it
ranks coordinates by magnitude and assigns Bernoulli keep-probabilities increasing
linearly with rank over $[\,d-\epsilon,\,d+\epsilon\,]$,
rescales survivors, then applies TIES-style sign consensus and normalisation
(\texttt{della\_magprune}, \texttt{sum} consensus). Giving larger weights a higher
survival chance is meant to keep important entries more often than uniform DARE. The
rank signal it relies on is exactly what bf16-quantised RLVR updates lack---the many
tied-at-zero coordinates share indistinguishable ranks---so it lands near the bottom of
the language table.

\paragraph{SCE~\citep{wan2025fusechat}.}
SCE is a matrix-aware, variance-driven merge: it optionally keeps the
top fraction of coordinates by cross-expert variance, weights each expert by the mean
square of its task vector (an energy weight), applies TIES-style majority-sign erasure,
and forms the sign-agreeing weighted average. In our configuration the element-selection
step is disabled, so its distinctive component is the energy-based per-expert weighting
plus sign election. Selecting high-variance directions and weighting by update energy is
meant to emphasise discriminative parameters, but the energy weighting again favours
high-norm experts, reproducing the supply-determined imbalance DESA targets.

\paragraph{RAM~\citep{yuan2026behavior}.}
RAM is designed for RL experts. On the flattened task vectors, it thresholds out
near-zero entries ($|\delta|>\epsilon$, default $10^{-5}$), then treats ``unique''
coordinates (touched by a single expert) and ``overlapping'' coordinates (touched by
several) differently: unique entries are kept as-is, while overlapping ones are averaged
over their contributing experts, before adding back to the base. This coordinate-partition
rule aims to preserve expert-specific edits while diluting only genuine conflicts. It
exploits the sparsity of RL updates directly, but still allocates budget coordinate-wise
rather than reasoning about each expert's delivered spectral energy.

\paragraph{Linear average.}
The plain weight-space average $\bm{\theta}=\tfrac1N\sum_i\bm{\theta}_i$, implemented as the
normalised linear operator with equal weights. Equivalently, it is Task Arithmetic with
the delta sum divided by $N$, applying a uniform $1/N$ shrinkage to the combined update
instead of leaving it at full scale. It reads no weight-internal signal and performs no
interference handling, making it the most basic model-soup baseline. The uniform
shrinkage tames the norm blow-up that hurts plain Task Arithmetic, but it still gives
every expert an equal, energy-blind budget regardless of how far each moved from the
base.

\paragraph{Karcher mean~\citep{wang2026functionality}.}
Karcher mean replaces the Euclidean average with the Riemannian (geodesic) mean on a
hypersphere: each weight tensor is split into a magnitude and a unit direction, the
directions are averaged along the manifold by an iterative log/exp fixed-point update
(default $10$ iterations, tolerance $10^{-5}$), and the result is rescaled by the
weighted average of the original norms. It treats weights as points on a sphere rather
than in flat space, handling direction and scale separately. It carries no notion of a
shared base or per-expert budget, and performs poorly on axes such as embodied control
that need a large delivered share.

\paragraph{MultiSLERP.}
A barycentric generalisation of spherical linear interpolation to $N$ experts. Working
relative to the base, it projects each task vector onto the unit hypersphere, builds
their weighted Euclidean mean as a tangent-space anchor, interpolates in that tangent
space, and maps the result back via the exponential map, finally rescaling by the
weighted average of the input norms. Like SLERP it preserves angular geometry rather
than averaging coordinates, but it requires the weighted sum to be non-degenerate. As a
purely geometric interpolator with no interference or budget model, it underperforms the
spectral methods on both pools.

\paragraph{Model Stock~\citep{jang2024model}.}
Model Stock uses the geometry of the fine-tuned checkpoints to pick an interpolation
ratio between their centre and the base. From the pairwise angle $\theta$ among the
experts' offsets from the base it computes $t=N\cos\theta/(1+(N-1)\cos\theta)$ and
returns $t\,\bar{\bm w}+(1-t)\bm{\theta}_0$, where $\bar{\bm w}$ is the mean of the experts. Tightly
aligned experts pull the merge toward their average, while poorly aligned ones pull it
back toward the base; it requires at least three models. Because RLVR experts are almost
mutually orthogonal, $t$ stays near the base, leaving recovery close to zero.

\subsection{Hardware and Runtime}
\label{sec:app-hardware}

Expert training, merging, and evaluation are run on nodes equipped with NVIDIA A100-80GB GPUs.
Merging itself is inexpensive: a single DESA merge is a one-shot spectral computation. Evaluation
dominates the cost; a full core sweep over the language pool completes in roughly 40 GPU-hours on
eight A100-80GB GPUs.

\section{More Experimental Results}

\subsection{Sensitivity to Rank and Global Scaling}

\textbf{Sensitivity to the global scaling coefficient.}
\Cref{tab:sc-ablation} shows that DESA is only mildly sensitive to the global scaling coefficient. Across the tested range, the macro average remains within a narrow band. This indicates that DESA’s gains mainly come from expert-level spectral allocation, while the global merge strength plays a comparatively secondary role.

\textbf{Sensitivity to Rank.}
We ablate the per-expert truncation rank by scaling the default TSV-style choice
\(k=\lfloor r/N \rfloor\). As shown in~\Cref{tab:app-rank}, DESA is fairly stable across a wide range of
lower-rank settings: the macro average remains close to the default \(68.62\%\) from
\(0.875\times\) down to \(0.25\times\) rank, and drops more clearly only at \(0.1\times\).
This suggests that DESA does not depend critically on a finely tuned rank choice, while the default
TSV-style rule remains a strong operating point.

\begin{table}[h]
\centering\small
\setlength{\tabcolsep}{8pt}
\caption{Sensitivity of DESA to the per-expert truncation rank on the language pool.}
\label{tab:app-rank}
\begin{tabular}{lcccccc}
\toprule
\textbf{$k/\lfloor r/N\rfloor$} & $1.0$ & $0.875$ & $0.75$ & $0.5$ & $0.25$ & $0.1$\\
\midrule
\textbf{Average (\%)} & $68.618$ & $68.180$ & $67.593$ & $67.800$ & $67.907$ & $67.205$\\
\bottomrule
\end{tabular}
\end{table}

\begin{table}[h]
  \centering\small
  \setlength{\tabcolsep}{2.6pt}
\caption{Ablation of the global scaling coefficient $s_c$ in DESA.}
  \label{tab:sc-ablation}
  \begin{tabular}{l ccccccc}
  \toprule
\textbf{  $s_c$   } & 1.00 & 1.20 & \textbf{1.25} & 1.28 & 1.30 & 1.32 & 1.38 \\
  \midrule
\textbf{  Average (\%)} & 68.5583 & 68.3077 & \textbf{68.6180} & 68.0686 & 68.3598 & 67.9180 & 68.0557 \\
  \bottomrule
  \end{tabular}
\end{table}

\subsection{Additional Per-Domain Results}
\Cref{tab:app-llm-perdomain-a,tab:app-llm-perdomain-b,tab:app-vlm-perdomain} give per-benchmark accuracy for both expert pools, complementing the domain-level
aggregates in~\Cref{tab:llm-main-rec,tab:vlm-main-rec}. 
The finer-grained results are consistent with the main-text picture:
DESA's improvements are not concentrated on a single benchmark, but broadly track the same
domain-level trends discussed in~\Cref{sec:experiment}.

\input{table/llm_per}

\revised{
\subsection{Comparison with Singular-Value Calibration Methods}
\label{app:svc_comparison}
Several recent works also involve magnitude or singular-value rescaling for model merging, notably SVC~\citep{li2026shared}, SWIM-Merging~\citep{li2026swim}, and DisTaC~\citep{yoshida2026distac}. 
While all four approaches rescale norms or singular values, they are designed for different post-training regimes and operate on fundamentally different mathematical objects (Table~\ref{tab:structural_comparison}). 
Specifically, SVC, SWIM-Merging, and DisTaC target standard supervised learning (e.g., ViT, Flan-T5, and SFT-trained LLMs), whereas DESA is built for the RLVR regime, where task vectors are tiny, nearly orthogonal (pairwise cosine $0.0018$), and highly heterogeneous in energy ($7.02\times$ spread). Three substantive distinctions separate DESA from these methods:
\begin{itemize}
    \item \textbf{Expert Attribution vs.\ Post-Summation Scaling (vs.\ SVC \& SWIM):} SVC and SWIM apply SVD to the \emph{already summed} update ($\Delta_{\mathrm{merged}}$), where expert attribution is no longer preserved. Conversely, DESA decomposes each expert separately and preserves explicit expert blocks ($B_i$) in the pooled orthogonal frame, directly enabling expert-level budget control.
    \item \textbf{Target Objective: Shared Directions vs.\ Budget Imbalance (vs.\ SVC):} SVC calibrates singular values inflated by shared-direction over-accumulation, whereas DESA resolves inter-expert budget imbalance caused by RLVR energy heterogeneity and safeguards vulnerable experts via retention floors.
    \item \textbf{Resource Assumptions (vs.\ SWIM \& DisTaC):} Unlike SWIM (requiring test-time gradient descent on unlabeled data) and DisTaC (requiring data-driven knowledge distillation), DESA and SVC are strictly one-shot, data-free, and training-free.
\end{itemize}}

\begin{table}[h]
\centering
\caption{Structural comparison between DESA and related rescaling-based merging methods.}
\label{tab:structural_comparison}
\small \setlength{\tabcolsep}{2pt}
\begin{tabular}{lllll}
\toprule
\textbf{Method} & \textbf{Role} & \textbf{Object rescaled} & \textbf{Granularity} & \textbf{Needs training} \\
\midrule
SVC & \textbf{plug-in} & Singular values of \textbf{shared directions} & Direction & No \\
SWIM-Merging & \textbf{plug-in} & Singular values via entropy min. & Direction & \textbf{Yes} (GD) \\
DisTaC &  \textbf{plug-in} & Frobenius \textbf{norm} of each task vector & Task vector & \textbf{Yes} (distillation) \\
\midrule
\textbf{DESA (ours)} & \textbf{Standalone operator} & \textbf{Expert-block delivered energy} & \textbf{Expert block} & \textbf{No} \\
\bottomrule
\end{tabular}
\end{table}

\begin{table}[t!]
\centering
\caption{Empirical comparison with SVC on the RLVR language pool.}
\label{tab:svc_empirical}
\small
\begin{tabular}{lccc}
\toprule
\textbf{Base Operator} & \textbf{Without SVC} & \textbf{With SVC} & $\boldsymbol{\Delta}$ \\
\midrule
Task Arithmetic & 62.13 & 67.98 & +5.85 \\
TIES & 65.66 & 67.49 & +1.83 \\
TSV & 66.57 & 67.09 & +0.52 \\
\midrule
\textbf{DESA (ours)} & \textbf{68.62} & --- & --- \\
\bottomrule
\end{tabular}
\end{table}
\revised{
To empirically compare with SVC under the exact same one-shot, training-free setting, we evaluate SVC  on our 5-expert RLVR language pool across three base operators (Table~\ref{tab:svc_empirical}). Reallocating expert-level delivered energy via DESA achieves $68.62\%$ ($+2.05$), outperforming all baseline+SVC combinations.
}

\section{Limitations and Future Work}
DESA is evaluated on RLVR expert pools derived from a shared base model, which aligns with a standard and practically relevant merging setting. An important direction for future work is to examine how the method behaves under broader conditions, such as larger expert collections or more heterogeneous expert pools. 
\revised{Second, while the retention floors are currently selected on a validation set, it would be valuable to develop more adaptive allocation mechanisms that automatically estimate expert- and layer-specific budget sensitivity}, and to explore the integration of DESA with lightweight post-merge refinement or routing strategies to further improve robustness and generalization.

%% file: table/llm_per.tex
\begin{table}[ht]
\centering 
\scriptsize
\caption{Per-benchmark accuracy for the language pool on the tabular reasoning,
tool-use, and embodied-control domains.  \textit{Oracle} is diagonal routing (each axis served by its own expert). \underline{Underlined} is the best value on each benchmark (excluding the base model and \textit{Oracle}). The mathematics and medical domains are reported in \Cref{tab:app-llm-perdomain-b}.}
\label{tab:app-llm-perdomain-a}
\begin{tabular}{l ccccccc c c}
\toprule
\textbf{Method} & \multicolumn{7}{c}{\textbf{Table}} & \textbf{Tool} & \textbf{Embodied} \\
\cmidrule(lr){2-8}\cmidrule(lr){9-9}\cmidrule(lr){10-10}
& \textbf{WTQ} & \textbf{HiTab} & \bf TabMWP &\bf TabMCQ &\bf FeTaQA &\bf TabFact &\bf PubHealthTab &\bf BFCL v3 &\bf ALFWorld \\
\midrule
SFT Base & 46.10 & 54.00 & 76.90 & 68.80 & 35.66 & 80.30 & 81.84 & 47.46 & 1.50 \\
\textit{Oracle} & 73.50 & 72.90 & 94.00 & 85.50 & 44.71 & 88.90 & 87.76 & 61.06 & 96.67 \\
\midrule
Average & 67.00 & 64.80 & 91.80 & 77.30 & 38.06 & 86.00 & 88.03 & 50.64 & 62.83 \\
TA & 71.00 & 74.00 & 96.70 & 0.90 & 42.64 & 79.60 & 86.97 & 39.42 & 94.83 \\
TIES & 73.00 & 71.50 & 93.60 & 27.80 & 40.42 & 87.00 & 88.82 & 51.18 & 91.83 \\
DARE & 73.00 & \underline{74.10} & \underline{97.40} & 1.00 & 42.35 & 80.50 & 85.92 & 39.48 & 94.67 \\
DARE-TIES & 72.00 & 73.20 & 95.80 & 0.70 & 42.55 & 79.30 & 85.39 & 37.17 & 94.50 \\
Breadcrumbs & 71.00 & 73.10 & 95.90 & 0.90 & 42.33 & 79.70 & 86.58 & 39.81 & 93.67 \\
DELLA & 71.30 & 72.90 & 96.00 & 0.90 & 42.42 & 78.50 & 85.39 & 35.99 & 94.33 \\
Model Stock & 46.40 & 53.20 & 77.10 & 72.00 & 35.47 & 82.50 & 83.55 & 45.81 & 3.67 \\
MultiSLERP & 63.40 & 62.80 & 87.70 & 77.60 & 37.76 & 86.30 & 86.84 & 50.36 & 49.83 \\
SCE & 72.20 & 73.00 & 93.10 & 28.20 & 40.63 & 87.70 & 90.13 & 50.76 & 91.83 \\
TSV & 72.00 & 73.80 & 95.70 & 36.10 & 42.64 & 86.10 & 90.26 & 55.52 & 90.33 \\
Iso-C & 71.90 & 72.80 & 95.70 & 61.90 & 42.00 & 85.60 & 88.68 & 56.68 & 90.83 \\
Karcher mean & 67.00 & 64.50 & 89.00 & \underline{79.00} & 38.52 & 84.80 & 88.16 & 51.86 & 49.00 \\
RAM & 70.40 & 72.00 & 93.70 & 38.60 & 39.92 & \underline{88.20} & \underline{90.53} & 51.74 & 91.33 \\
RAM+ & 72.40 & 71.50 & 92.60 & 38.10 & 40.32 & 86.70 & 89.21 & 52.09 & 91.33 \\
ISO-Merger & \underline{75.60} & 73.50 & 96.70 & 10.00 & 41.46 & 85.50 & 89.08 & 48.29 & 92.83 \\
\midrule
\rowcolor{Light}
\textbf{DESA (ours)} & 71.20 & 73.70 & 96.00 & 61.80 & \underline{44.09} & 86.80 & 87.50 & \underline{57.06} & \underline{95.00} \\
\bottomrule
\end{tabular}
\end{table}

\begin{table}[ht]
\centering
\scriptsize \setlength{\tabcolsep}{5pt}
\caption{{Per-benchmark accuracy for the language pool (mathematics and medical domains).}}
\label{tab:app-llm-perdomain-b}
\begin{tabular}{l cccc cccc}
\toprule
\bf Method & \multicolumn{4}{c}{\bf Math} & \multicolumn{4}{c}{\bf Medical} \\
\cmidrule(lr){2-5}\cmidrule(lr){6-9}
&\bf  AIME &\bf  AMC & \bf MATH-500 & \bf OlympiadBench & \bf MMLU-Pro-Health & \bf MedMCQA & \bf MedQA & \bf PubMedQA \\
\midrule
SFT Base & 8.02 & 51.56 & 72.80 & 39.17 & 56.85 & 55.99 & 63.55 & 66.10 \\
\textit{Oracle} & 14.58 & 68.83 & 79.00 & 45.99 & 62.71 & 60.98 & 71.33 & 74.00 \\
\midrule
Average & 10.10 & 56.09 & 77.80 & 42.73 & 59.78 & 58.26 & 66.22 & 70.10 \\
Task Arithmetic & 11.98 & 60.23 & 71.20 & 31.16 & \underline{63.94} & 61.39 & 72.43 & \underline{75.00} \\
TIES & 12.50 & 63.44 & 79.20 & 42.43 & 62.96 & 60.98 & 71.41 & 72.80 \\
DARE & 11.67 & 59.84 & 70.00 & 30.56 & 62.84 & 61.08 & 71.96 & 74.60 \\
DARE-TIES & 11.56 & 59.14 & 65.40 & 28.78 & 63.57 & 61.27 & 72.90 & 74.90 \\
Breadcrumbs & 13.02 & 59.92 & 68.80 & 31.16 & 63.81 & 61.44 & 72.74 & 74.70 \\
DELLA & 10.52 & 58.67 & 66.60 & 28.78 & 63.45 & 61.25 & 72.66 & \underline{75.00} \\
Model Stock & 6.25 & 52.19 & 73.40 & 39.32 & 55.13 & 55.92 & 64.65 & 67.20 \\
MultiSLERP & 9.06 & 57.34 & 76.80 & 42.28 & 61.00 & 57.92 & 65.04 & 68.40 \\
SCE & 12.50 & \underline{64.14} & 80.00 & 42.14 & 63.08 & 61.46 & 71.64 & 74.10 \\
TSV & 12.40 & 62.58 & 79.60 & 43.47 & 61.98 & 60.70 & 70.54 & 72.90 \\
Iso-C & 10.73 & 61.56 & 79.00 & 42.43 & 61.49 & 60.41 & 69.05 & 72.10 \\
Karcher mean & 8.96 & 54.92 & 77.00 & 39.76 & 57.82 & 58.55 & 67.56 & 69.40 \\
RAM & 11.67 & 63.67 & \underline{80.80} & 41.39 & 61.74 & 60.17 & 70.46 & 74.20 \\
RAM+ & 12.29 & 61.95 & 79.80 & 41.99 & 61.12 & 60.55 & 71.64 & 74.00 \\
ISO-Merger & \underline{13.85} & 63.44 & 76.80 & 39.47 & 63.20 & \underline{61.94} & \underline{73.21} & 73.60 \\
\midrule
\rowcolor{Light}
\textbf{DESA (ours)} & 11.98 & 61.33 & 80.60 & \underline{45.40} & 62.35 & 60.32 & 70.38 & 74.00 \\
\bottomrule
\end{tabular}
\end{table}

\begin{table}[t]
\centering
\scriptsize \setlength{\tabcolsep}{3.5pt}
\caption{Per-benchmark accuracy for the vision-language pool.}
\label{tab:app-vlm-perdomain}
\begin{tabular}{l ccc cc ccc c}
\toprule
\bf Method & \multicolumn{3}{c}{\bf Spatial} & \multicolumn{2}{c}{\bf VidObjLoc} & \multicolumn{3}{c}{\bf Temporal} & \bf Math \\
\cmidrule(lr){2-4}\cmidrule(lr){5-6}\cmidrule(lr){7-9}\cmidrule(lr){10-10}
& \bf Maze & \bf SPAR-Bench & \bf MMSI-Bench & \bf STVG & \bf GOT-10k & \bf ActivityNet & \bf Charades-STA & \bf ANet-RTL & \bf Geometry3K \\
\midrule
SFT Base & 55.00 & 38.81 & 28.60 & 27.34 & 47.23 & 21.14 & 55.18 & 19.50 & 66.06 \\
\textit{Oracle} & 70.14 & 40.23 & 30.70 & 39.17 & 78.91 & 41.77 & 63.31 & 35.11 & 73.38 \\
\midrule
Average & 61.23 & 39.73 & 29.30 & 34.14 & 52.78 & 33.41 & 60.28 & 31.03 & 68.72 \\
Task Arithmetic & 70.19 & 41.11 & 29.80 & 39.11 & 78.85 & 39.22 & 61.46 & 29.90 & 71.88 \\
TIES & 63.53 & 40.42 & 28.70 & 38.75 & 78.87 & 41.01 & 63.00 & 33.66 & 69.72 \\
DARE & 70.44 & 41.49 & 29.70 & 39.05 & 78.85 & 39.21 & 61.44 & 29.61 & 71.05 \\
DARE-TIES & 69.73 & 41.67 & 29.60 & 38.93 & 78.81 & 38.96 & 61.23 & 29.56 & 72.88 \\
Breadcrumbs & 69.98 & 41.44 & 29.00 & 38.89 & 78.79 & 38.66 & 60.93 & 29.07 & 70.22 \\
DELLA & 69.83 & 41.59 & 28.40 & 39.02 & 78.80 & 38.53 & 60.76 & 28.79 & 70.22 \\
Model Stock & 55.68 & 38.17 & 28.20 & 29.19 & 48.42 & 22.43 & 55.95 & 20.82 & 65.72 \\
MultiSLERP & 62.68 & 39.87 & 29.80 & 34.47 & 53.96 & 34.32 & 60.56 & 32.30 & 68.05 \\
SCE & 63.33 & 40.58 & 29.60 & 39.14 & 78.91 & 41.01 & 63.03 & 33.70 & 70.72 \\
TSV & 67.18 & 40.42 & 29.60 & 37.19 & 74.03 & 40.92 & {63.45} & \underline{34.74} & 69.72 \\
Iso-C & 66.93 & 40.78 & 29.90 & 37.41 & 70.69 & 41.19 & \underline{63.57} & 34.29 & 71.21 \\
Karcher mean & 62.23 & 40.12 & 29.30 & 35.02 & 57.09 & 35.38 & 61.07 & 33.29 & 68.72 \\
RAM & 63.93 & 40.61 & 29.60 & 38.87 & 78.57 & 41.04 & 63.13 & 33.79 & 71.55 \\
RAM+ & 64.28 & 40.60 & 29.20 & 38.68 & 78.57 & 41.01 & 63.14 & 33.59 & 71.21 \\
ISO-Merger & 67.83 & 41.23 & 28.60 & \underline{39.19} & \underline{79.01} & 40.85 & 62.92 & 32.80 & 69.88 \\
\midrule
\rowcolor{Light}
\textbf{DESA (ours)} & \underline{76.59} & \underline{41.84} & \underline{30.40} & 38.61 & 78.03 & \underline{41.54} & 63.37 & 34.31 & \underline{75.04} \\
\bottomrule
\end{tabular}
\end{table}